\PassOptionsToPackage{sort&compress}{natbib}
\documentclass{amii}

\usepackage{environ}
\usepackage{fontawesome5}
\usepackage{tabularx}
\usepackage{array}
\usepackage{xurl}

\setcitestyle{numbers,square,comma}

\newcommand{\doi}[1]{doi: {\urlstyle{rm}\nolinkurl{#1}}}

\crefname{figure}{Figure}{Figures}
\crefname{table}{Table}{Tables}
\crefname{section}{Section}{Sections}
\crefname{subsection}{Section}{Sections}
\crefname{appendix}{Appendix}{Appendices}
\crefname{subappendix}{Appendix}{Appendices}
\crefname{subsubappendix}{Appendix}{Appendices}

\usepackage{cuted} 
\usepackage{caption} 

\usepackage{xspace}
\newcommand{\paper}{SeeFixBench\xspace}
\newcommand{\benchmarksplit}{SeeFixBench-Split\xspace}
\usepackage{multirow}
\usepackage{pgfplots}
\pgfplotsset{compat=newest}
\usepackage{subcaption}
\definecolor{tioGray}{HTML}{999999}
\definecolor{tioOrange}{HTML}{E69F00}
\definecolor{tioPink}{HTML}{CC79A7}
\definecolor{tioBlueA}{HTML}{9ECAE1}
\definecolor{tioBlueB}{HTML}{4292C6}
\definecolor{tioBlueC}{HTML}{08519C}
\definecolor{tioBlue}{HTML}{0072B2}
\definecolor{tioGreen}{HTML}{009E73}
\definecolor{tioSlate}{HTML}{6E6E6E}

\graphicspath{{figures/}}

\usepackage[most]{tcolorbox}
\usepackage{xcolor}

\definecolor{PromptBlue}{HTML}{365C78}
\definecolor{PromptLight}{HTML}{EAF1F7}
\definecolor{PromptRule}{HTML}{D8E1E8}

\newtcolorbox{promptbox}{
    enhanced,
    colback=white,
    colframe=PromptBlue,
    boxrule=0.5pt,
    arc=1mm,
    left=3mm,
    right=3mm,
    top=2mm,
    bottom=2mm,
    titlerule=0pt,
    colbacktitle=PromptLight,
    coltitle=PromptBlue,
    fonttitle=\bfseries\small,
    title=SYSTEM PROMPT,
    attach boxed title to top left={
        yshift=-0.5mm,
        xshift=0mm
    },
    boxed title style={
        boxrule=0pt,
        arc=0pt,
        left=3mm,
        right=3mm,
        top=1mm,
        bottom=1mm
    }
}
\newenvironment{tiopromptoutputs}{%
  \begin{list}{\arabic{enumi}.}{%
    \usecounter{enumi}\setlength{\leftmargin}{1.5em}%
    \setlength{\labelwidth}{1.1em}\setlength{\labelsep}{0.4em}%
    \setlength{\topsep}{2pt}\setlength{\partopsep}{0pt}%
    \setlength{\itemsep}{2pt}\setlength{\parsep}{0pt}%
  }%
}{\end{list}}

\RenewEnviron{abstract}{\global\let\abstractlist\BODY}

\newcommand{\releasestatement}{}

\renewenvironment{strip}{}{}
\providecommand{\nolinenumbers}{}

\NewCommandCopy{\fullincludegraphics}{\includegraphics}
\newcommand{\columnincludegraphics}[2][]{{%
  \setlength{\linewidth}{0.6\linewidth}%
  \setlength{\columnwidth}{\linewidth}%
  \fullincludegraphics[#1]{#2}}}
\AtBeginEnvironment{figure}{\let\includegraphics\columnincludegraphics}

\newcommand{\maketitlesupplementary}{%
  \setcounter{page}{\supplementfirstpage}%
  \renewcommand{\thepage}{\arabic{page}}%
  \suppressfloats[t]%
  {\huge\bfseries\color{amiinight} Appendix\par}}

\AtBeginEnvironment{strip}{\RenewDocumentEnvironment{center}{+b}{}{}}

\title{Seeing Is Not Repairing: \\ Benchmarking Feedback for 3D Programs}

\author[1,6,*]{Wenjia~Jiang}
\author[2,*]{Anqi~Li}
\author[3]{Xin~Zhao}
\author[4]{Zhixue~Song}
\author[5]{Chenru~Wang}
\author[2]{Boyan~Han}
\author[2]{Xu~Yang}
\author[3]{Xiaoke~Zhu}
\author[2]{Wanyuan~Wang}
\author[1,6,\ddag,\dag]{Zhou~Yang}
\affiliation[1]{University of Alberta}
\affiliation[2]{Southeast University}
\affiliation[3]{Henan University}
\affiliation[4]{Emotion Machine Lab}
\affiliation[5]{Independent Researcher}
\affiliation[6]{Alberta Machine Intelligence Institute (Amii)}
\affiliation[\ddag]{Canada CIFAR AI Chair}
\affiliation[\dag]{Corresponding author}
\affiliation[*]{Equal contribution}
\shorttitle{Seeing Is Not Repairing: Benchmarking Feedback for 3D Programs}
\shortauthors{Jiang et al.}

\renewcommand\metadataformat[2][]{{\small \ifstrempty{#1}{}{{\bfseries #1:} }#2}}
\urldef{\codelink}\url{https://github.com/jwj1342/SeeFixBench}
\metadata{\faEnvelope~\email{wj8@ualberta.ca}, \email{zy25@ualberta.ca}}
\metadata{\faGithub~\codelink}
\date{November 2026}

\begin{document}
\begin{abstract}
Coding agents increasingly write programs that build 3D objects and refine them with feedback from a verifier that checks whether the rendered objects look as intended.
For these objects, many defects stay invisible at rest, and existing evaluations rarely separate what an agent sees from what the verifier tells it.
To measure which feedback helps a coding agent repair 3D programs, we build \paper{}, a benchmark of 900 pairs of reference and candidate programs, half with injected structural or kinematic defects.
The agent receives the same initial renderings and scan protocol under every feedback condition, so the conditions differ only in the feedback text.
Joint motion from a single viewpoint exposes 43 of 44 human-confirmed defective cases, most of which stay hidden in a front view at rest.
With identical initial renderings, the agent repairs 37.1\% of attempts without feedback, 47.7\% with pixel differences, and 85.6\% with an upper-bound verdict, whereas zero-shot vision-language verifiers lower success to 24.2\%.
Fine-tuning on \paper{} raises the defect F1 of these verifiers from 0 to between 15 and 30 on validation and leads to more successful repairs than zero-shot fixed-scan verification.
When supervised only on defects annotated as exposed, the verifiers name the correct defect and cite only revealing renderings in 25 to 31\% of their validation findings.
Our results show that seeing a defect does not tell an agent how to repair it.
\providecommand{\releasestatement}{We will release our code, benchmark data, and annotations to advance 3D generation with coding agents.}%
\releasestatement
\end{abstract}

\maketitle
\begin{figure}[ht]
\input{sections/teaser}
\end{figure}
\section{Introduction}
\label{sec:intro}

A 3D object can be written as a program that builds its parts and specifies how they move. The program states the geometry, parts, and joints of the object explicitly, so each of them can be inspected and edited in code. Object programs provide interactive assets for robot learning~\cite{articulateanything} and for virtual worlds~\cite{worldcoderbench}, where each object must behave as a real object does, in both its states and its motion. For example, the door of the cabinet in \cref{fig:teaser} must swing open around its hinge without passing through the cabinet walls.
To produce interactive assets automatically, recent vision-language agents generate object programs in Three.js~\cite{threejs}, Blender Python~\cite{blender}, and parametric CAD from images or text~\cite{scenecraft,threedgpt,real2code,articulateanything}.
They refine the programs with visual feedback. In each round of refinement, the agent renders the object and checks whether the rendering looks as intended, for example by comparing the rendering with a reference image or a text description~\cite{scenecraft,blenderalchemy}. If the rendering looks as intended, the agent accepts the program, and otherwise the agent revises the code.

However, a rendering that looks as intended shows only that the object is correct in the rendered pose and says nothing about how it moves. In \cref{fig:teaser}, the cabinet program has the wrong hinge axis for its door. The cabinet looks correct while the door is closed, yet the door passes through the side wall when it opens. Detecting an error in the motion of a part requires rendering the object in a pose where the error becomes visible, so choosing which joint states and viewpoints to render is part of verifying the program.

Rendering the right joint states and viewpoints makes a defect visible, but a visible defect does not yet tell the agent what to change. The agent must still infer which part or joint is wrong and how to correct it. A verifier can supply part of this inference through its verdict, which states whether the program is wrong and, ideally, what is wrong. Current verdicts can be unreliable. On WorldCoder-Bench, vision-language scores of screenshots are essentially uncorrelated with expert-written behavioral tests, and an agent that inspects the source for eight steps still passes 45.6\% of worlds that score below 30\% on those tests~\cite{worldcoderbench}. Other verifiers answer questions about rendered views~\cite{cadcodeverify}, describe discrepancies in rendered motion~\cite{articulateanything}, or move the camera to inspect occluded regions~\cite{viga}, and their feedback improves the refined output. The reported comparisons, however, rarely hold the renderings fixed while changing the verdict, so the effect of the verdict itself, helpful or misleading, stays hidden.

This hidden effect motivates us to measure whether a verdict helps repair beyond the renderings themselves, and which kind of verdict does. To this end, we build \paper{}, a benchmark of 900 cases, each pairing a reference program with a candidate program. Half of the candidates are exact copies of their references, and the other half carry one or two injected defects of five structural and kinematic types. Both programs are rendered under the same fixed scan, a predefined sequence of viewpoints and joint states, and exposure records list the renderings in which each defect is visible. \paper{} evaluates feedback by its effect on repair. A coding model revises each defective candidate with the same initial renderings and scan protocol whatever feedback it receives, so different kinds of feedback differ only in their text. Independent geometric checks decide whether a repair succeeds.

Current verifiers can give unreliable verdicts, so we also fine-tune vision-language verifiers at three model sizes on \paper{} to diagnose defects from the paired renderings. Each verifier returns a verdict whose findings name the defect type, the affected part or joint, and the renderings that support the finding. Not every injected defect is visible in the renderings, so we train the verifiers with two kinds of targets. Ordinary supervision uses all injected defects as targets and cites every rendering, whereas Evidence supervision keeps only the defects visible in the input and cites the renderings that reveal them. We compare these verifiers with no feedback, pixel differences, zero-shot verifiers, and an upper bound that tells the coding model which injected defects remain.

Our experiments show that most defects become visible only when a joint moves. Joint motion from a single viewpoint exposes 43 of the 44 human-confirmed defective validation cases. Seeing a defect, however, is not repairing it. With identical initial renderings, the coding model repairs 37.1\% of attempts without feedback and 85.6\% with an upper-bound verdict that names the remaining injected defects. The kind of feedback also matters. Pixel differences raise success to 47.7\% and a zero-shot 8B verifier lowers success to 24.2\%, whereas the same verifier fine-tuned on \paper{} reaches 43.2\%. Under Evidence supervision, 25 to 31\% of validation findings name the correct defect and cite only renderings in which the defect can be seen, so each of these findings can be checked against its cited renderings.  

Our contributions are as follows.
\begin{itemize}
  \item We build \paper{}, a benchmark of 900 reference and candidate program pairs with exposure records and a repair protocol that isolates the effect of feedback.
  \item We fine-tune vision-language verifiers that cite the renderings supporting each finding, trained on all injected defects or only on visible ones.
  \item We show that, with the renderings fixed, the verdict alone moves repair success from 24.2\% to 85.6\%, and we analyze which observations expose defects.
\end{itemize}

\section{Related Work}
\label{sec:related}

\paragraph{Program-based 3D generation.}
Neural fields, Gaussian splats, and diffusion-based generators represent 3D content without explicit parts or joints~\cite{nerf,gaussiansplatting,dreamfusion,trellis}. Programs state the parts and joints of an object, so each of them can be inspected and edited. Program-based methods generate CAD operation sequences~\cite{deepcad,cadrecode}, part-based shape programs~\cite{shapeassembly}, procedural scenes~\cite{scenecraft,threedgpt,scenecode}, and code for objects with movable parts~\cite{real2code,articulateanything}. BlenderLLM trains models to generate Blender scripts through instruction tuning and iterative self-improvement~\cite{blenderllm}. Several program-based methods refine the program by rendering it and revising the code when the rendering disagrees with the input~\cite{scenecraft,blenderalchemy,articulateanything}. 3DCodeEdit studies instruction-guided Blender program editing and finds that reviewers' descriptions of visual errors help models revise their code~\cite{threedcodeedit}. \paper{} evaluates feedback for repairing structural and kinematic defects in 3D programs.

\paragraph{Verifying generated 3D content.}
Several systems turn renderings into feedback for a coding model. CADCodeVerify answers visual questions about rendered CAD objects~\cite{cadcodeverify}, Articulate-Anything describes discrepancies in rendered motion~\cite{articulateanything}, VIGA moves the camera to inspect occluded regions~\cite{viga}, and SAGE combines visual and physics-based critics to refine simulation-ready scenes~\cite{sage}. CADReview evaluates error detection and correction in CAD programs~\cite{cadreview}. Its ReCAD framework generates diagnostic feedback and uses that feedback to revise the program. BlenderGym benchmarks code-based Blender editing and studies how dividing inference compute between generation and verification affects performance~\cite{blendergym}. Other benchmarks evaluate the judgments themselves. Gen3DEval scores generated objects from rendered views~\cite{gen3deval}. 3D-DefectBench examines how the choice of model, rendering protocol, visual inputs, and prompts affects agreement with human defect labels~\cite{defectbench3d}. Beyond 3D assets, Prometheus-Vision trains a visual judge to provide feedback and scores based on user-defined criteria~\cite{prometheusvision}. MM-CRITIC evaluates multimodal critique across basic, correction, and comparison tasks~\cite{mmcritic}. VL-RewardBench and WorldCoder-Bench expose limitations of vision-language judges~\cite{vl_rewardbench,worldcoderbench}. \paper{} measures whether verifier feedback helps a coding model repair the program when the input renderings are held fixed. Independent geometric checks determine whether each repair succeeds.

\section{Problem Formulation}
\label{sec:problem}
\label{sec:formulation}

\begin{figure*}[t]
  \centering
  \includegraphics[width=0.96\linewidth]{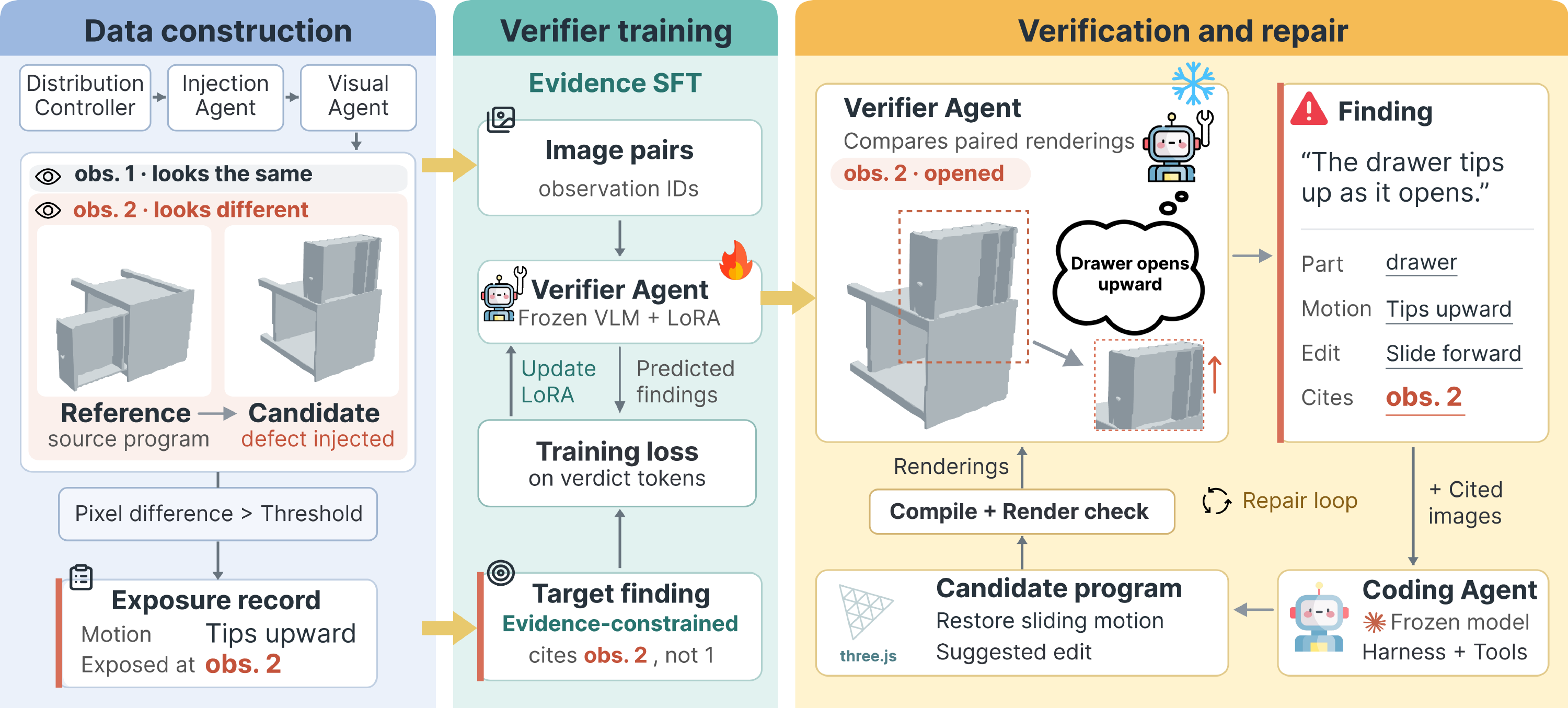}
  \caption{\textbf{Overview of \paper{}.}
  The left panel builds a case. Three agents inject an assigned defect into the reference program, here a drawer that should slide but tips upward. The paired renderings look the same at rest but differ once the drawer opens, so the exposure record marks the second observation.
  The middle panel trains the verifier with Evidence SFT, whose target finding cites only the observation that shows the defect.
  The right panel runs the repair loop. The verifier reports that the drawer tips up as it opens and cites the second observation, the coding model edits the program to restore the sliding motion, and the edited program is rendered again for the next round. The same cited observation thus links case construction, verifier training, and repair.}
  \label{fig:pipeline}
\end{figure*}

A coding model $G$ repairs a program $C$ that builds a 3D object from named parts and the joints between them. A verified reference program $R$ defines the target object. The coding model can see renderings of $R$ but not its code. Let $C_t$ be the candidate after $t$ repair rounds. Repair starts from $C_0=C$ and lasts at most $T$ rounds, and it succeeds when the final program passes geometric checks against $R$ that no model sees.

An observation $o$ consists of a viewpoint and a joint configuration. For a program $P$, $\mathrm{render}(P,o)$ runs $P$, moves its joints to the configuration of $o$, and returns the image seen from the viewpoint of $o$. The fixed scan $\phi=(o_1,\dots,o_n)$ lists the observations rendered in every round. We write $X_t$ for the $n$ image pairs $\big(\mathrm{render}(R,o_i),\mathrm{render}(C_t,o_i)\big)$ together with the task description and the names of the parts and joints, and $X$ for $X_0$.

In each round, a verifier $V$ reads $X_t$ and returns feedback, and the coding model writes $C_{t+1}=G(C_t,X_t,V(X_t))$. The verifier sees no code, and it can be a separate vision-language model or the coding model itself prompted as a verifier. A model verifier returns a verdict $y=(s,F)$. The status $s$ is \textsc{pass}, \textsc{fail}, or \textsc{uncertain}, and \textsc{uncertain} means that the images are not enough to decide. Each finding $f\in F$ gives a defect type, the affected part or joint, a severity, and a suggested edit, and cites the observations $E_f\subseteq\{1,\dots,n\}$ that show the defect. Whether a defect can be seen depends on $\phi$. A wrong joint axis, for example, changes the renderings only after the joint moves.

\section{\texorpdfstring{\paper{}}{SeeFixBench}}
\label{sec:method}

\Cref{fig:pipeline} gives an overview of \paper{}. We build paired reference and candidate programs and record which observations expose each defect. We then train vision-language verifiers on these records with supervised fine-tuning (SFT) and run the repair loop with each verifier.

\subsection{Data Construction}
\label{sec:data}

To judge whether the feedback that a verifier gives on a candidate program is correct, we must know exactly what is wrong with the program. We therefore create candidates by injecting known defects into correct programs, and we record every defect and the observations that show it. The correct program serves as the reference $R$, so the candidate and the reference can be rendered under the same observations and compared image by image. We start from real objects with movable parts, which allow kinematic defects as well as structural ones. A kinematic defect usually shows up only when a joint moves.

We take objects from PartNet-Mobility~\cite{sapien}, which stores each object in the Unified Robot Description Format (URDF), a file format that lists the parts of an object and the joints that move them. For each object, we convert its URDF file into a reference program $R$ in Three.js~\cite{threejs} that keeps its geometry, part structure, joints, and motion ranges. To check the conversion, we compare the world-space vertex positions of $R$ with those of the URDF file at the rest configuration, the joint limits and midpoints, and three random joint configurations. We accept $R$ only if the largest difference is below $10^{-5}$\,m.

For each reference program $R$, we build two kinds of candidate programs $C$, and we write $\Delta$ for the set of defects in $C$. A correct candidate is identical to $R$, so $\Delta=\emptyset$. A defective candidate is $R$ with one or two injected defects. Structure defects displace or rotate a part, and Kinematics defects corrupt a joint axis, reverse a motion, or offset a joint anchor. Three agents produce the defective candidates. A distribution controller assigns each case a defect type, a difficulty level, and a split. An injection agent then edits the code of $R$ to introduce the assigned defects, and a visual agent renders $R$ and the edited program and checks whether the rendered differences correspond to the intended defects. We discard candidates that fail this check. The same agents also build a broader taxonomy of 29 defect types, which contains the five types above. Two human experts cross-check the validation cases without access to the injection record.

\paper{} contains 900 cases, 300 at each of the three difficulty levels, and half of the cases are correct candidates. The levels differ in the injected defects and in the fixed scan $\phi$. A defective Easy or Medium candidate contains one defect, which is a joint-axis error, reversed motion, or part displacement. Hard adds joint-anchor offsets and part rotations, and every defective Hard candidate in validation and test combines two defects. Easy observes one viewpoint at rest and at the joint limit, Medium also includes the joint midpoint, and Hard observes all three joint states from two viewpoints. A case therefore has $n=2$, 3, or 6 observations, that is, four, six, or twelve images, and all models receive the same images for a case.

An observation $o_i$ exposes a defect $\delta\in\Delta$ when $\delta$ makes $\mathrm{render}(R,o_i)$ and $\mathrm{render}(C,o_i)$ differ, and the exposure set $\mathrm{Ex}(\delta)\subseteq\{1,\dots,n\}$ contains the indices of these observations. We decide whether two renderings differ with a fixed pixel-difference threshold. For cases with two injected defects, exposure is recorded at the case level and associated with the first annotated defect.

\subsection{Verifier Training}
\label{sec:training}

Existing vision-language models are not trained to return a verdict whose findings cite observations. We therefore fine-tune a pretrained vision-language model with LoRA~\cite{lora} on \paper{}, whose injection records and exposure sets give training targets without manual labeling. Each training example pairs the input $X$ of a case with a target verdict $y^\star=(s^\star,F^\star)$, written as a token sequence, and training minimizes
\begin{equation}
\mathcal{L}(\theta)=-\sum_{k=1}^{|y^\star|}\log p_\theta\big(y^\star_k\mid X,\,y^\star_{<k}\big),
\label{eq:sft}
\end{equation}
where $\theta$ denotes the LoRA parameters, $p_\theta$ the verifier's conditional token probability, $|y^\star|$ the target length, $y^\star_k$ its $k$-th token, and $y^\star_{<k}$ the preceding token sequence.

The main design choice is which defects a target should name. A defect can be present in the program while no observation exposes it, that is, $\mathrm{Ex}(\delta)=\emptyset$. A verifier trained to report such a defect is rewarded for naming defects that the images do not show. We compare two kinds of targets that differ in this choice, which we call Ordinary SFT and Evidence SFT. We write a target finding as the defect it describes and the observations it cites, $f=(\delta,E_f)$. The two kinds use the finding sets
\begin{align}
F^\star_{\mathrm{Ord}}&=\{(\delta,\{1,\dots,n\})\mid\delta\in\Delta\},\label{eq:target_ord}\\
F^\star_{\mathrm{Evi}}&=\{(\delta,\mathrm{Ex}(\delta))\mid\delta\in\Delta,\ \mathrm{Ex}(\delta)\neq\emptyset\}.\label{eq:target_evi}
\end{align}
Evidence SFT targets thus name only the defects that the images show, and each target finding can be checked against the images it cites. Both kinds set the status by
\begin{equation}
s^\star=\begin{cases}
\textsc{pass}, & \Delta=\emptyset,\\
\textsc{fail}, & F^\star\neq\emptyset,\\
\textsc{uncertain}, & \text{otherwise},
\end{cases}
\label{eq:target_status}
\end{equation}
so \textsc{uncertain} arises only under Evidence SFT, for a defective candidate with no exposed defect. Both kinds use the same pretrained model, training cases, and inputs $X$.

The verifier writes the whole verdict as JSON. Besides $s$ and $F$, a verdict gives a confidence, a summary, and its limitations. Suggested edits in the targets come from defect-specific templates, such as correcting the joint axis to match the motion of the reference program.

\subsection{Verification and Repair}
\label{sec:deploy}

The right panel of \cref{fig:pipeline} shows the repair loop. In each round, we render $R$ and the current program $C_t$ under $\phi$, the verifier compares the image pairs in $X_t$, and the coding model edits the code given the feedback $V(X_t)$. In the example, the verifier reports that the drawer tips upward as it opens and cites the second observation, and the coding model restores the sliding motion. The edited program is rendered again in the next round. A verifier \textsc{pass} is sent to the coding model as feedback but does not end the attempt, which ends when the coding model stops or after round $T$.

We compare four kinds of verifiers while keeping $G$ and $\phi$ fixed, so a difference in repair success between two verifiers measures the value of their feedback. Without a verifier, the coding model receives no feedback. The pixel-difference verifier marks, for each observation, whether $\mathrm{render}(R,o_i)$ and $\mathrm{render}(C_t,o_i)$ differ, and names no defect. A model verifier returns the verdict $V(X_t)$ with the observations that each finding cites. The verdict is valid only if every finding cites at least one observation, a \textsc{fail} verdict has at least one finding, a \textsc{pass} verdict has none, and an \textsc{uncertain} verdict explains why the images are not enough. An invalid verdict is replaced by \textsc{uncertain}.

The ground-truth verifier builds its verdict from $\Delta$ alone. It gives one finding for each defect in $\Delta$ that $C_t$ has not yet fixed, as judged by the correctness checks. Each finding cites $\mathrm{Ex}(\delta)$ when it is nonempty and all $n$ observations otherwise. Because it relies on knowing $\Delta$, the ground-truth verifier gives an upper bound on the value of feedback.

\section{Experiments}
\label{sec:experiments}

\subsection{Experimental Setup}
\label{sec:setup}

\begin{figure*}[t]
  \centering
  \includegraphics[width=0.95\linewidth]{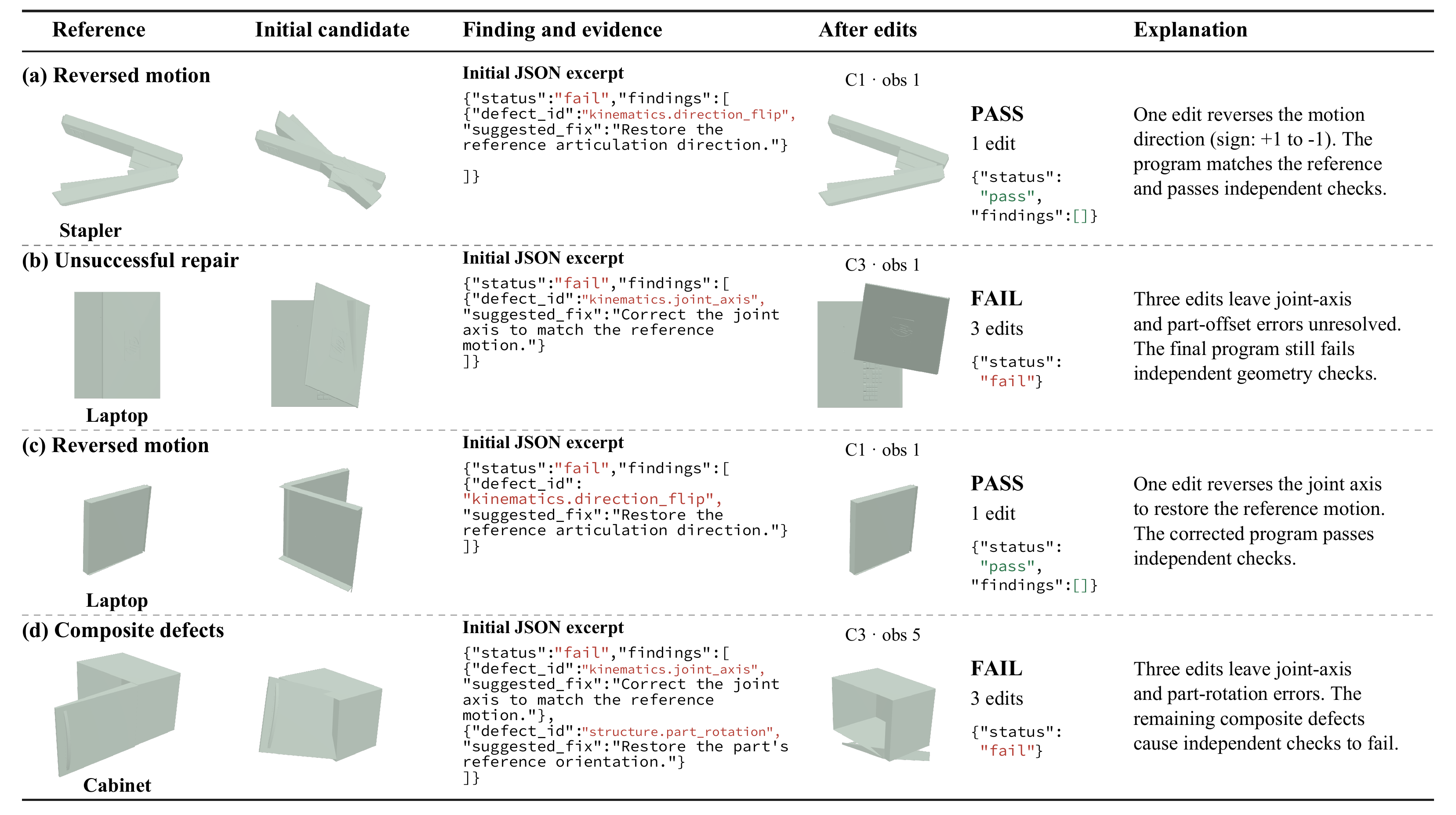}
  \caption{\textbf{Qualitative examples of verification and repair.}
  Rows show (a) reversed motion in a stapler, repaired, (b) joint-axis and part-offset errors in a laptop, unrepaired, (c) reversed motion in the same laptop, repaired, and (d) joint-axis and part-rotation errors in a cabinet, unrepaired. Each row pairs reference, initial candidate, and post-edit renderings at a matched observation, with excerpts of the verifier JSON and an explanation of the outcome. Red highlights reported defects or failure; green marks a post-repair pass verdict. Images are presentation re-renders, and the four examples serve only as illustrations. Identifying a defect does not ensure that the edit repairs it.}
  \label{fig:qualitative}
\end{figure*}

\paragraph{Data and protocol.}
The training, validation, and test splits of \paper{} contain 600, 120, and 180 cases from 281, 60, and 90 distinct objects, and no object appears in more than one split. The two experts confirmed all 60 correct and 44 of the 60 defective validation candidates, and we exclude the other 16 cases from the main \paper{} validation and repair analyses. Recognition is evaluated on the remaining 104 validation cases, 60 clean and 44 defective, and on the 180 test cases with their construction labels. Repair is evaluated on the 44 defective validation cases, and the other analyses use subsets of the 104 validation cases. Each repair condition has three runs, which are repeated coding-model runs for fixed verifiers and one run per training seed for trained verifiers, and the second coding model has one run per condition because of API usage limits.

\paragraph{Evaluation metrics.}
Repair success is the fraction of attempts whose final programs pass the independent checks against the reference at rest and at the prescribed joint states. Every part must reach bounding-box IoU $\ge 0.9$ and surface Chamfer distance $\le 5$\,mm, and the triangle and draw-call counts may not exceed those of the reference. A verifier \textsc{pass} alone does not count as success. Defect correction rate is the fraction of injected defects corrected, pooled by defect type into the 40 kinematic defects that need joint motion and the 14 structural defects visible at rest. Repair cost is measured by generator calls and generated tokens per attempt, reported as Iter.\ and Tokens in thousands, respectively.

Base, Ordinary SFT, and Evidence SFT use the same \paper{} Evidence targets on each split. An invalid verdict counts as an incorrect prediction. Defect F1 is macro-averaged over five categories, assigning zero to categories without positive targets. Part-localization micro-F1, reported as Loc.\ F1, requires exact category and part-set matches. Evidence support is the fraction of predicted findings that correctly identify the category, joint, and affected parts, cite at least one observation, and cite only observations revealing the defect.

\paragraph{Implementation details.}
We compare Qwen3-VL~\cite{qwen3vl} at 2B, 4B, and 8B without fine-tuning and with Ordinary or Evidence SFT. The primary coding model is Qwen3.8-27B~\cite{qwen38_27b}, whose parameters remain fixed throughout repair; Kimi K3~\cite{kimik3} is the second coding model, evaluated without a verifier, with pixel-difference feedback, and with ground-truth diagnoses. For repair, the zero-shot 8B verifier receives either the rest view or the fixed scan, while the primary coding model also serves as a zero-shot verifier with the fixed scan; trained repair verifiers use the 2B and 8B models. Each repair attempt runs at most $T=3$ rounds. On the training split, Ordinary SFT has 300 \textsc{pass} and 300 \textsc{fail} targets, and Evidence SFT has 300 \textsc{pass}, 279 \textsc{fail}, and 21 \textsc{uncertain} targets. SFT trains for three epochs with AdamW~\cite{adamw}, a learning rate of $2\times10^{-4}$, and one case per update, using LoRA with rank 8 and scaling parameter $\alpha=16$. SFT results are means over three training seeds, and zero-shot models use one run. The smaller verifiers diagnose each case from all its images jointly, using greedy decoding and at most 512 new tokens. Both coding models are also evaluated as zero-shot diagnosis baselines with thinking and their default sampling parameters. For repair, the primary coding model is served with vLLM~\cite{vllm} with thinking enabled and its default sampling parameters, while the second is accessed through its API with the provider's default reasoning and sampling settings; both generate at most 32{,}768 tokens per call. We render each program by running its Three.js code in a headless browser, and training and diagnosis run on NVIDIA L40S GPUs. The local experimental server is equipped with two NVIDIA GeForce RTX 5090 D v2 GPUs, each with 24 GB of memory. A separate repair setup uses OpenHands~\cite{openhands} with Qwen3.8-Flash~\cite{qwen38_flash} as the coding model and differs from the main experiment in its generator, stopping rule, and feedback conditions.


\begin{table*}[t]
  \centering
  \small
  \setlength{\tabcolsep}{4pt}
  \renewcommand{\arraystretch}{1.0}
  \caption{\textbf{Effect of verification on program repair on \paper{}.} Each condition uses 132 attempts, 44 cases over 3 runs, with identical initial renderings, Motion and Rest pool 40 kinematic and 14 structural defects over the three runs, and differences from no verifier are in percentage points, computed before rounding. The feedback text alone moves the success of Qwen3.8-27B from 24.2\% to 85.6\%.}
  \label{tab:repair}
  \begin{tabular}{@{}l cc cc cc@{}}
    \toprule
    & \multicolumn{2}{c}{\textbf{Success rate $\uparrow$}} & \multicolumn{2}{c}{\textbf{Defect correction $\uparrow$}} & \multicolumn{2}{c}{\textbf{Repair cost $\downarrow$}} \\
    \cmidrule(lr){2-3} \cmidrule(lr){4-5} \cmidrule(l){6-7}
    \textbf{Verifier} & \textbf{Qwen3.8-27B} & \textbf{vs.\ none} & \textbf{Motion} & \textbf{Rest} & \textbf{Iter.} & \textbf{Tokens (k)} \\
    \midrule
    No verifier & 37.1 & -- & 45.8 & 33.3 & 1.6 & 27.6 \\
    pixel difference & 47.7 & +10.6 & 59.2 & 35.7 & 1.5 & 27.0 \\
    zero-shot Qwen3-VL-8B, at rest & 36.4 & -0.8 & 43.3 & 19.0 & 1.3 & 21.2 \\
    zero-shot Qwen3-VL-8B, fixed scan & 24.2 & -12.9 & 28.3 & 4.8 & 1.6 & 22.6 \\
    zero-shot Qwen3.8-27B, fixed scan & 24.2 & -12.9 & 28.3 & 23.8 & 1.4 & 20.4 \\
    Fine-tuned 2B, Ordinary & 37.9 & +0.8 & 40.8 & 23.8 & 1.5 & 23.4 \\
    Fine-tuned 2B, Evidence & 31.1 & -6.1 & 27.5 & 35.7 & 1.3 & 19.4 \\
    Fine-tuned 8B, Evidence & 43.2 & +6.1 & 47.5 & 31.0 & 1.4 & 20.2 \\
    Ground-truth diagnosis & 85.6 & +48.5 & 82.5 & 90.5 & 1.2 & 16.0 \\
    \bottomrule
  \end{tabular}
\end{table*}

\subsection{Qualitative Results}
\label{sec:qualitative}

\Cref{fig:qualitative} presents four selected validation episodes, two successful and two unsuccessful.

In (a) and (c), diagnoses of reversed motion guide a single edit that restores the stapler and laptop, respectively; both pass the independent checks. The two laptop episodes provide a direct contrast on the same object, since correcting reversed motion succeeds in (c), whereas the joint-axis diagnosis in (b) leads to three edits that leave axis and part-offset errors unresolved. A relevant diagnosis can thus provide an editing target without ensuring that the required correction is implemented.

The cabinet in (d) extends this failure to composite defects, where both the joint-axis and part-rotation errors are identified yet remain after three edits. Together, these cases distinguish identifying a defect from repairing its effects and show why the edited program requires independent verification.

\subsection{Quantitative Results}
\label{sec:quantitative}
\label{sec:results_repair}
\label{sec:results_grounding}

\paragraph{Feedback utility.}
\Cref{tab:repair} compares feedback conditions, with every coding model receiving the complete fixed scan of its current candidate.
Ground-truth diagnoses raise the primary coding model's success from 37.1\% without any verifier to 85.6\%.
The gap persists with the second coding model, from 38.6\% to 77.3\%, as reported in the supplementary material.

Pixel-difference feedback marks where the renderings differ but names no defect, and raises success from 37.1\% to 47.7\%, the best non-privileged result, against 85.6\% with ground-truth diagnoses. Knowing where renderings differ thus recovers only about a fifth of the gain from knowing what is wrong; the second coding model shows a smaller pixel gain.
Both zero-shot fixed-scan verifiers reduce repair success relative to no feedback. The zero-shot 8B verifier never reports a finding and answers \textsc{uncertain} on 94\% of its fixed-scan verdicts, yet success falls to 24.2\% and rest-defect corrections from 14 to 2 of 42, while at rest success stays at 36.4\%, so feedback without findings can lower success.
Fine-tuning improves over these baselines but inconsistently, as 8B Evidence is 6.1 points above no feedback while 2B Evidence remains below it and below 2B Ordinary.
All trained verifiers remain well below the ground-truth condition, which also corrects 82.5\% of motion and 90.5\% of rest defects with the fewest iterations and tokens. In a separate OpenHands repair setup described in the supplementary material, the 2B Ordinary verifier raises success from 1.5\% to 28.0\%.


\begin{table*}[t]
  \centering
  \small
  \setlength{\tabcolsep}{4pt}
  \caption{\textbf{Recognition, localization, and evidence support on the \paper{} validation and test splits.} Fine-tuned rows average over training seeds and zero-shot rows use one run. A dash marks undefined support when a model reports no finding. Evidence supervision achieves 21.5\% to 31.1\% evidence support across model sizes.}
  \label{tab:recognition}
  \begin{tabular}{@{}ll ccc ccc@{}}
    \toprule
    & & \multicolumn{3}{c}{\textbf{Validation}} & \multicolumn{3}{c}{\textbf{Test}} \\
    \cmidrule(lr){3-5} \cmidrule(lr){6-8}
    \textbf{Model} & \textbf{Supervision}
    & \textbf{Defect F1 $\uparrow$} & \textbf{Loc.\ F1 $\uparrow$} & \textbf{Support $\uparrow$}
    & \textbf{Defect F1 $\uparrow$} & \textbf{Loc.\ F1 $\uparrow$} & \textbf{Support $\uparrow$} \\
    \midrule

    \multirow{3}{*}{Qwen3-VL-2B}
    & Zero-shot & 0.0 & 0.0 & -- & 0.0 & 0.0 & -- \\
    & Ordinary
    & 26.1 & 34.4 & 0.0 & 27.9 & 33.0 & 0.0 \\
    & Evidence
    & 22.9 & 26.7 & 25.5 & 25.0 & 23.2 & 21.5 \\
    \midrule

    \multirow{3}{*}{Qwen3-VL-4B}
    & Zero-shot & 0.0 & 0.0 & -- & 0.0 & 0.0 & -- \\
    & Ordinary
    & 15.3 & 25.2 & 0.0 & 17.9 & 22.3 & 0.0 \\
    & Evidence
    & 19.1 & 29.0 & 26.9 & 22.1 & 31.5 & 29.9 \\
    \midrule

    \multirow{3}{*}{Qwen3-VL-8B}
    & Zero-shot & 0.0 & 0.0 & -- & 0.0 & 0.0 & -- \\
    & Ordinary
    & 29.6 & 42.4 & 0.0 & 36.4 & 46.0 & 0.0 \\
    & Evidence
    & 22.4 & 36.4 & 31.1 & 20.5 & 31.0 & 28.9 \\
    \midrule

    Qwen3.8-27B & Zero-shot
    & 20.2 & 11.4 & 0.0 & 4.5 & 1.8 & 0.0 \\
    Kimi K3 & Zero-shot
    & 20.2 & 8.5 & 1.4 & 13.2 & 12.0 & 3.2 \\

    \bottomrule
  \end{tabular}
\end{table*}

\paragraph{Diagnostic reliability.}
Fine-tuning enables valid defect diagnosis.
To examine the verifier's contribution to the repair gap, \cref{tab:recognition} compares what the models extract from the same visual inputs and how their findings cite those observations.
The smaller zero-shot verifiers return well-formed verdicts without findings, mostly \textsc{uncertain}, whereas fine-tuning raises defect F1 to between 15 and 30 on validation at every size. Fine-tuned verifiers also reach 25.2 to 42.4 Loc.\ F1, against at most 11.4 for zero-shot models. Both larger zero-shot models report defects, each with 20.2 F1 on validation, but their validation evidence support is 0.0\% and 1.4\%, respectively. On test, the two larger zero-shot models fall to 4.5 and 13.2 F1, respectively, below every fine-tuned verifier. Higher F1 does not necessarily imply better repair, as 8B Evidence has the lowest F1 of the trained verifiers in \cref{tab:repair} but the highest success.

\subsection{Effect of Evidence Supervision}
\label{sec:ablation}

\begin{figure}[t]
  \centering
  \ifdefined\fullincludegraphics
    \let\includegraphics\fullincludegraphics
    \includegraphics[width=\textwidth]{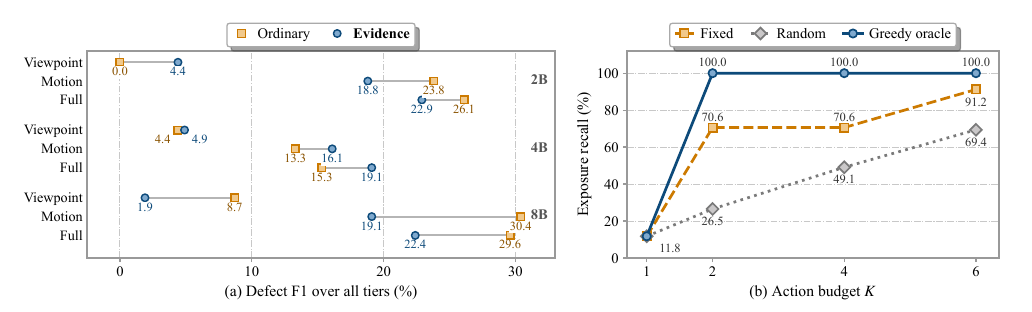}
  \else
    \includegraphics[width=\linewidth]{figures/observation_conditions.pdf}
  \fi
  \caption{\textbf{Observation conditions and observation order.} (a) Defect F1 over all tiers for Ordinary and Evidence SFT, averaged over three training seeds; the viewpoint row covers the 30 Hard cases and the other rows all 104 cases. (b) Defect-exposure recall of Fixed, Random, and a privileged greedy oracle on 34 single-defect validation cases as the action budget $K$ grows. Joint motion reaches nearly the F1 of the full sequence, and the oracle exposes every defect from $K=2$ while Fixed and Random do not reach full recall.}
  \label{fig:headroom}
\end{figure}

Evidence supervision makes findings checkable but does not consistently improve diagnosis.
In \cref{tab:recognition}, Evidence models reach nonzero support at every size on both splits, while Ordinary models, trained to cite all observations, score zero.
Defect F1 does not follow support, since Ordinary is higher at 2B and 8B and Evidence at 4B, and the 2B Evidence verifier also gives lower repair success than 2B Ordinary.
Neither kind of supervision teaches the verifier to recognize missing evidence.
When we remove the revealing observations from the 37 defective validation cases that keep at least one other observation, the mean fraction of cases naming the withheld defect falls from between 30 and 53\% to between 3 and 17\%.
No trained verifier answers \textsc{uncertain}, and they return \textsc{pass} on 68 to 90\% of these still-defective programs, with no consistent difference between Ordinary and Evidence.
The verifiers thus equate an unseen defect with correctness.

\subsection{Effect of Observations}
\label{sec:results_headroom}
\label{sec:results_acquisition}
\label{sec:results_oracle_selection}

We compare viewpoint changes using both rest views, joint motion using the first viewpoint and all joint states, and the full sequence $\phi$ that combines both, scoring the same checkpoints without retraining.
Joint motion exposes 43 of the 44 defective validation cases and the full sequence all of them, whereas viewpoint changes exist only for the 30 Hard cases and expose 4 of their 10 defective cases.
\Cref{fig:headroom}(a) shows that higher exposure does not guarantee higher F1; on the Hard cases, adding viewpoints to the motion-only scan lowers F1 for 2B Ordinary but raises it for 8B Ordinary, as detailed in the supplementary material.
Observation order further determines exposure recall, the fraction of defects exposed by the first $K$ observations from an extended pool of 12 static viewpoints and single-joint states. Fixed follows a preset order, Random averages 100 orders, and the greedy oracle picks the observation exposing the most new defects.
On 34 single-defect validation cases, a privileged greedy oracle exposes every defect at $K=2$, while Fixed reaches 70.6\% and Random 26.5\%, and both still leave cases unexposed at $K=6$, as shown in \cref{fig:headroom}(b).
The oracle uses exposure records unavailable in deployment.


\section{Conclusion}
\label{sec:conclusion}

Seeing a defect in a 3D program does not tell a coding agent how to repair it. We introduced \paper{}, a benchmark that holds the renderings fixed and measures how much the verdict given to a coding agent contributes to repair. Joint motion from a single viewpoint reveals the defect in almost every defective case. With the same renderings, however, the coding model repairs only 37.1\% of attempts without feedback, against 85.6\% with an upper-bound verdict that names the remaining defects. The verdict can move success in both directions. Zero-shot vision-language verifiers lower success to 24.2\%, whereas the same 8B verifier fine-tuned on \paper{} reaches 43.2\%. Under Evidence supervision, 25 to 31\% of the validation findings name the correct defect and cite only the renderings that reveal it. By separating what an agent sees from what a verifier tells it, \paper{} makes the feedback in 3D program repair measurable. The benchmark gives the field a common testbed for verifiers that help coding agents build interactive assets with correct motion.

\bibliographystyle{assets/plainnat}
\bibliography{main}

\begin{thebibliography}{39}
\providecommand{\natexlab}[1]{#1}
\providecommand{\url}[1]{\texttt{#1}}
\expandafter\ifx\csname urlstyle\endcsname\relax
  \providecommand{\doi}[1]{doi: #1}\else
  \providecommand{\doi}{doi: \begingroup \urlstyle{rm}\Url}\fi

\bibitem[Alrashedy et~al.(2025)Alrashedy, Tambwekar, Zaidi, Langwasser, Xu, and
  Gombolay]{cadcodeverify}
Kamel Alrashedy, Pradyumna Tambwekar, Zulfiqar~Haider Zaidi, Megan Langwasser,
  Wei Xu, and Matthew~C. Gombolay.
\newblock Generating {CAD} code with vision-language models for 3d designs.
\newblock In \emph{The Thirteenth International Conference on Learning
  Representations, {ICLR} 2025, Singapore, April 24-28, 2025}. OpenReview.net,
  2025.
\newblock \url{https://openreview.net/forum?id=BLWaTeucYX}.

\bibitem[{Blender Foundation}()]{blender}
{Blender Foundation}.
\newblock {Blender}: Free and open source 3d creation software.
\newblock \url{https://www.blender.org/about/}.
\newblock Accessed 2026-11-17.

\bibitem[Chen et~al.(2025)Chen, Hei, Liu, Wei, Deng, Xie, Cai, and
  Li]{cadreview}
Jiali Chen, Xusen Hei, Hongfei Liu, Yuancheng Wei, Zikun Deng, Jiayuan Xie,
  Yi~Cai, and Qing Li.
\newblock Cadreview: Automatically reviewing {CAD} programs with error
  detection and correction.
\newblock In Wanxiang Che, Joyce Nabende, Ekaterina Shutova, and Mohammad~Taher
  Pilehvar, editors, \emph{Proceedings of the 63rd Annual Meeting of the
  Association for Computational Linguistics (Volume 1: Long Papers), {ACL}
  2025, Vienna, Austria, July 27 - August 1, 2025}, pages 9909--9927.
  Association for Computational Linguistics, 2025.
\newblock \doi{10.18653/V1/2025.ACL-LONG.489}.
\newblock \url{https://doi.org/10.18653/v1/2025.acl-long.489}.

\bibitem[Du et~al.(2024)Du, Chen, Zan, Li, Wang, Song, Li, Hu, and
  Wang]{blenderllm}
Yuhao Du, Shunian Chen, Wenbo Zan, Peizhao Li, Mingxuan Wang, Dingjie Song,
  Bo~Li, Yan Hu, and Benyou Wang.
\newblock Blenderllm: Training large language models for computer-aided design
  with self-improvement.
\newblock \emph{CoRR}, abs/2412.14203, 2024.
\newblock \doi{10.48550/ARXIV.2412.14203}.
\newblock \url{https://doi.org/10.48550/arXiv.2412.14203}.

\bibitem[Gu et~al.(2025)Gu, Huang, Je, Yang, and Guibas]{blendergym}
Yunqi Gu, Ian Huang, Jihyeon Je, Guandao Yang, and Leonidas~J. Guibas.
\newblock Blendergym: Benchmarking foundational model systems for graphics
  editing.
\newblock In \emph{{IEEE/CVF} Conference on Computer Vision and Pattern
  Recognition, {CVPR} 2025, Nashville, TN, USA, June 11-15, 2025}, pages
  18574--18583. Computer Vision Foundation / {IEEE}, 2025.
\newblock \doi{10.1109/CVPR52734.2025.01731}.
\newblock
  \url{https://openaccess.thecvf.com/content/CVPR2025/html/Gu\_BlenderGym\_Benchmarking\_Foundational\_Model\_Systems\_for\_Graphics\_Editing\_CVPR\_2025\_paper.html}.

\bibitem[Hu et~al.(2022)Hu, Shen, Wallis, Allen{-}Zhu, Li, Wang, Wang, and
  Chen]{lora}
Edward~J. Hu, Yelong Shen, Phillip Wallis, Zeyuan Allen{-}Zhu, Yuanzhi Li,
  Shean Wang, Lu~Wang, and Weizhu Chen.
\newblock Lora: Low-rank adaptation of large language models.
\newblock In \emph{The Tenth International Conference on Learning
  Representations, {ICLR} 2022, Virtual Event, April 25-29, 2022}.
  OpenReview.net, 2022.
\newblock \url{https://openreview.net/forum?id=nZeVKeeFYf9}.

\bibitem[Hu et~al.(2024)Hu, Iscen, Jain, Kipf, Yue, Ross, Schmid, and
  Fathi]{scenecraft}
Ziniu Hu, Ahmet Iscen, Aashi Jain, Thomas Kipf, Yisong Yue, David~A. Ross,
  Cordelia Schmid, and Alireza Fathi.
\newblock Scenecraft: An {LLM} agent for synthesizing 3d scenes as blender
  code.
\newblock In Ruslan Salakhutdinov, Zico Kolter, Katherine~A. Heller, Adrian
  Weller, Nuria Oliver, Jonathan Scarlett, and Felix Berkenkamp, editors,
  \emph{Forty-first International Conference on Machine Learning, {ICML} 2024,
  Vienna, Austria, July 21-27, 2024}, volume 235 of \emph{Proceedings of
  Machine Learning Research}, pages 19252--19282. {PMLR} / OpenReview.net,
  2024.
\newblock \url{https://proceedings.mlr.press/v235/hu24g.html}.

\bibitem[Huang et~al.(2024)Huang, Yang, and Guibas]{blenderalchemy}
Ian Huang, Guandao Yang, and Leonidas~J. Guibas.
\newblock Blenderalchemy: Editing 3d graphics with vision-language models.
\newblock In Ales Leonardis, Elisa Ricci, Stefan Roth, Olga Russakovsky,
  Torsten Sattler, and G{\"{u}}l Varol, editors, \emph{Computer Vision - {ECCV}
  2024 - 18th European Conference, Milan, Italy, September 29-October 4, 2024,
  Proceedings, Part {LXXXIX}}, volume 15147 of \emph{Lecture Notes in Computer
  Science}, pages 297--314. Springer, 2024.
\newblock \doi{10.1007/978-3-031-73024-5\_18}.
\newblock \url{https://doi.org/10.1007/978-3-031-73024-5\_18}.

\bibitem[Jones et~al.(2020)Jones, Barton, Xu, Wang, Jiang, Guerrero, Mitra, and
  Ritchie]{shapeassembly}
R.~Kenny Jones, Theresa Barton, Xianghao Xu, Kai Wang, Ellen Jiang, Paul
  Guerrero, Niloy~J. Mitra, and Daniel Ritchie.
\newblock Shapeassembly: learning to generate programs for 3d shape structure
  synthesis.
\newblock \emph{{ACM} Trans. Graph.}, 39\penalty0 (6):\penalty0 234:1--234:20,
  2020.
\newblock \doi{10.1145/3414685.3417812}.
\newblock \url{https://doi.org/10.1145/3414685.3417812}.

\bibitem[Kerbl et~al.(2023)Kerbl, Kopanas, Leimk{\"{u}}hler, and
  Drettakis]{gaussiansplatting}
Bernhard Kerbl, Georgios Kopanas, Thomas Leimk{\"{u}}hler, and George
  Drettakis.
\newblock 3d gaussian splatting for real-time radiance field rendering.
\newblock \emph{{ACM} Trans. Graph.}, 42\penalty0 (4):\penalty0 139:1--139:14,
  2023.
\newblock \doi{10.1145/3592433}.
\newblock \url{https://doi.org/10.1145/3592433}.

\bibitem[Kwon et~al.(2023)Kwon, Li, Zhuang, Sheng, Zheng, Yu, Gonzalez, Zhang,
  and Stoica]{vllm}
Woosuk Kwon, Zhuohan Li, Siyuan Zhuang, Ying Sheng, Lianmin Zheng, Cody~Hao Yu,
  Joseph Gonzalez, Hao Zhang, and Ion Stoica.
\newblock Efficient memory management for large language model serving with
  pagedattention.
\newblock In Jason Flinn, Margo~I. Seltzer, Peter Druschel, Antoine Kaufmann,
  and Jonathan Mace, editors, \emph{Proceedings of the 29th Symposium on
  Operating Systems Principles, {SOSP} 2023, Koblenz, Germany, October 23-26,
  2023}, pages 611--626. {ACM}, 2023.
\newblock \doi{10.1145/3600006.3613165}.
\newblock \url{https://doi.org/10.1145/3600006.3613165}.

\bibitem[Le et~al.(2025)Le, Xie, Liang, Wang, Yang, Ma, Vedder, Krishna,
  Jayaraman, and Eaton]{articulateanything}
Long Le, Jason Xie, William Liang, Hung{-}Ju Wang, Yue Yang, Yecheng~Jason Ma,
  Kyle Vedder, Arjun Krishna, Dinesh Jayaraman, and Eric Eaton.
\newblock Articulate-anything: Automatic modeling of articulated objects via a
  vision-language foundation model.
\newblock In \emph{The Thirteenth International Conference on Learning
  Representations, {ICLR} 2025, Singapore, April 24-28, 2025}. OpenReview.net,
  2025.
\newblock \url{https://openreview.net/forum?id=s3FTX4Ay55}.

\bibitem[Lee et~al.(2024)Lee, Kim, Park, Kim, and Seo]{prometheusvision}
Seongyun Lee, Seungone Kim, Sue~Hyun Park, Geewook Kim, and Minjoon Seo.
\newblock Prometheus-vision: Vision-language model as a judge for fine-grained
  evaluation.
\newblock In Lun{-}Wei Ku, Andre Martins, and Vivek Srikumar, editors,
  \emph{Findings of the Association for Computational Linguistics, {ACL} 2024,
  Bangkok, Thailand and virtual meeting, August 11-16, 2024}, volume {ACL} 2024
  of \emph{Findings of {ACL}}, pages 11286--11315. Association for
  Computational Linguistics, 2024.
\newblock \doi{10.18653/V1/2024.FINDINGS-ACL.672}.
\newblock \url{https://doi.org/10.18653/v1/2024.findings-acl.672}.

\bibitem[Li et~al.(2025)Li, Wei, Xie, Yang, Song, Wang, An, Liu, Li, Lin, Kong,
  and Liu]{vl_rewardbench}
Lei Li, Yuancheng Wei, Zhihui Xie, Xuqing Yang, Yifan Song, Peiyi Wang, Chenxin
  An, Tianyu Liu, Sujian Li, Bill~Yuchen Lin, Lingpeng Kong, and Qi~Liu.
\newblock Vl-rewardbench: {A} challenging benchmark for vision-language
  generative reward models.
\newblock In \emph{{IEEE/CVF} Conference on Computer Vision and Pattern
  Recognition, {CVPR} 2025, Nashville, TN, USA, June 11-15, 2025}, pages
  24657--24668. Computer Vision Foundation / {IEEE}, 2025.
\newblock \doi{10.1109/CVPR52734.2025.02296}.
\newblock
  \url{https://openaccess.thecvf.com/content/CVPR2025/html/Li\_VL-RewardBench\_A\_Challenging\_Benchmark\_for\_Vision-Language\_Generative\_Reward\_Models\_CVPR\_2025\_paper.html}.

\bibitem[Loshchilov and Hutter(2019)]{adamw}
Ilya Loshchilov and Frank Hutter.
\newblock Decoupled weight decay regularization.
\newblock In \emph{7th International Conference on Learning Representations,
  {ICLR} 2019, New Orleans, LA, USA, May 6-9, 2019}. OpenReview.net, 2019.
\newblock \url{https://openreview.net/forum?id=Bkg6RiCqY7}.

\bibitem[Lu et~al.(2026)Lu, Xu, Yu, Jiang, Yu, Wang, Yang, Zhang, Wang, He, and
  Liang]{worldcoderbench}
Shuo Lu, Yinuo Xu, Kecheng Yu, Siru Jiang, Yongcan Yu, Yubin Wang, Haitao Yang,
  Yuxiang Zhang, Bin Wang, Ran He, and Jian Liang.
\newblock Worldcoder-bench: Benchmarking physically grounded 3d world
  synthesis.
\newblock \emph{CoRR}, abs/2606.01869, 2026.
\newblock \doi{10.48550/ARXIV.2606.01869}.
\newblock \url{https://doi.org/10.48550/arXiv.2606.01869}.

\bibitem[Maiti et~al.(2025)Maiti, Agapito, and Kokkinos]{gen3deval}
Shalini Maiti, Lourdes Agapito, and Filippos Kokkinos.
\newblock Gen3deval: Using vllms for automatic evaluation of generated 3d
  objects.
\newblock In \emph{{IEEE/CVF} Conference on Computer Vision and Pattern
  Recognition, {CVPR} 2025, Nashville, TN, USA, June 11-15, 2025}, pages
  18552--18562. Computer Vision Foundation / {IEEE}, 2025.
\newblock \doi{10.1109/CVPR52734.2025.01729}.
\newblock
  \url{https://openaccess.thecvf.com/content/CVPR2025/html/Maiti\_Gen3DEval\_Using\_vLLMs\_for\_Automatic\_Evaluation\_of\_Generated\_3D\_Objects\_CVPR\_2025\_paper.html}.

\bibitem[Mandi et~al.(2025)Mandi, Weng, Bauer, and Song]{real2code}
Zhao Mandi, Yijia Weng, Dominik Bauer, and Shuran Song.
\newblock Real2code: Reconstruct articulated objects via code generation.
\newblock In \emph{The Thirteenth International Conference on Learning
  Representations, {ICLR} 2025, Singapore, April 24-28, 2025}. OpenReview.net,
  2025.
\newblock \url{https://openreview.net/forum?id=CAssIgPN4I}.

\bibitem[Mildenhall et~al.(2020)Mildenhall, Srinivasan, Tancik, Barron,
  Ramamoorthi, and Ng]{nerf}
Ben Mildenhall, Pratul~P. Srinivasan, Matthew Tancik, Jonathan~T. Barron, Ravi
  Ramamoorthi, and Ren Ng.
\newblock Nerf: Representing scenes as neural radiance fields for view
  synthesis.
\newblock In Andrea Vedaldi, Horst Bischof, Thomas Brox, and Jan{-}Michael
  Frahm, editors, \emph{Computer Vision - {ECCV} 2020 - 16th European
  Conference, Glasgow, UK, August 23-28, 2020, Proceedings, Part {I}}, volume
  12346 of \emph{Lecture Notes in Computer Science}, pages 405--421. Springer,
  2020.
\newblock \doi{10.1007/978-3-030-58452-8\_24}.
\newblock \url{https://doi.org/10.1007/978-3-030-58452-8\_24}.

\bibitem[{OpenAI}(2026)]{gpt6astra}
{OpenAI}.
\newblock {GPT-6 Astra} model.
\newblock \url{https://developers.openai.com/api/docs/models/gpt-6-astra},
  2026.
\newblock Accessed 2026-11-17.

\bibitem[{OpenHands Team}(2026)]{openhands_sdk}
{OpenHands Team}.
\newblock {OpenHands SDK}.
\newblock \url{https://pypi.org/project/openhands-sdk/1.62.0/}, 2026.
\newblock Version 1.62.0. Accessed 2026-11-17.

\bibitem[Poole et~al.(2023)Poole, Jain, Barron, and Mildenhall]{dreamfusion}
Ben Poole, Ajay Jain, Jonathan~T. Barron, and Ben Mildenhall.
\newblock Dreamfusion: Text-to-3d using 2d diffusion.
\newblock In \emph{The Eleventh International Conference on Learning
  Representations, {ICLR} 2023, Kigali, Rwanda, May 1-5, 2023}. OpenReview.net,
  2023.
\newblock \url{https://openreview.net/forum?id=FjNys5c7VyY}.

\bibitem[{Qwen}(2026)]{qwen38_27b}
{Qwen}.
\newblock {Qwen3.8-27B}.
\newblock \url{https://huggingface.co/Qwen/Qwen3.8-27B}, 2026.
\newblock Accessed 2026-11-16.

\bibitem[{Qwen Team}(2026)]{qwen38_flash}
{Qwen Team}.
\newblock {Qwen3.8-Flash}.
\newblock \url{https://www.qwencloud.com/models/qwen3.8-flash}, 2026.
\newblock API model identifier: qwen3.8-flash. Accessed 2026-11-17.

\bibitem[Rukhovich et~al.(2025)Rukhovich, Dupont, Mallis, Cherenkova, Kacem,
  and Aouada]{cadrecode}
Danila Rukhovich, Elona Dupont, Dimitrios Mallis, Kseniya Cherenkova, Anis
  Kacem, and Djamila Aouada.
\newblock Cad-recode: Reverse engineering {CAD} code from point clouds.
\newblock In \emph{{IEEE/CVF} International Conference on Computer Vision,
  {ICCV} 2025, Honolulu, HI, USA, October 19-25, 2025}, pages 9801--9811.
  {IEEE}, 2025.
\newblock \doi{10.1109/ICCV51701.2025.00914}.
\newblock \url{https://doi.org/10.1109/ICCV51701.2025.00914}.

\bibitem[Sun et~al.(2025)Sun, Han, Deng, Wang, Qin, and Gould]{threedgpt}
Chunyi Sun, Junlin Han, Weijian Deng, Xinlong Wang, Zishan Qin, and Stephen
  Gould.
\newblock 3d-gpt: Procedural 3d modeling with large language models.
\newblock In \emph{International Conference on 3D Vision, 3DV 2025, Singapore,
  March 25-28, 2025}, pages 1253--1263. {IEEE}, 2025.
\newblock \doi{10.1109/3DV66043.2025.00119}.
\newblock \url{https://doi.org/10.1109/3DV66043.2025.00119}.

\bibitem[Team(2026)]{kimik3}
Kimi Team.
\newblock Kimi {K3:} open frontier intelligence.
\newblock \emph{CoRR}, abs/2607.24653, 2026.
\newblock \doi{10.48550/ARXIV.2607.24653}.
\newblock \url{https://doi.org/10.48550/arXiv.2607.24653}.

\bibitem[Team(2025)]{qwen3vl}
Qwen Team.
\newblock Qwen3-vl technical report.
\newblock \emph{CoRR}, abs/2511.21631, 2025.
\newblock \doi{10.48550/ARXIV.2511.21631}.
\newblock \url{https://doi.org/10.48550/arXiv.2511.21631}.

\bibitem[{Three.js Contributors}(2024)]{threejs}
{Three.js Contributors}.
\newblock {three.js}: Javascript 3d library.
\newblock \url{https://github.com/mrdoob/three.js/releases/tag/r170}, 2024.
\newblock Version 0.170.0 (r170). Accessed 2026-11-17.

\bibitem[Wang et~al.(2026{\natexlab{a}})Wang, Zhao, Yu, Li, Yong, Yang, Chen,
  Du, He, Zhao, and Wu]{threedcodeedit}
Binjie Wang, Xinran Zhao, Shoubin Yu, Xiang Li, Silong Yong, Chenyang Yang,
  Tianyu Chen, Ruofei Du, He~He, Chen Zhao, and Tongshuang Wu.
\newblock {3DCodeEdit}: Benchmarking instruction-guided {3D} program editing.
\newblock \emph{CoRR}, abs/2610.38231, 2026{\natexlab{a}}.
\newblock \doi{10.48550/arXiv.2610.38231}.
\newblock \url{https://arxiv.org/abs/2610.38231}.

\bibitem[Wang et~al.(2026{\natexlab{b}})Wang, Wang, Li, Yang, Lin, Li, and
  Cheng]{scenecode}
Puyi Wang, Yuhao Wang, Linjie Li, Zhengyuan Yang, Kevin~Qinghong Lin, Yangguang
  Li, and Yu~Cheng.
\newblock Scenecode: Executable world programs for editable indoor scenes with
  articulated objects.
\newblock \emph{CoRR}, abs/2605.19587, 2026{\natexlab{b}}.
\newblock \doi{10.48550/ARXIV.2605.19587}.
\newblock \url{https://doi.org/10.48550/arXiv.2605.19587}.

\bibitem[Wang et~al.(2025)Wang, Li, Song, Xu, Tang, Zhuge, Pan, Song, Li,
  Singh, Tran, Li, Ma, Zheng, Qian, Shao, Muennighoff, Zhang, Hui, Lin, and
  et~al.]{openhands}
Xingyao Wang, Boxuan Li, Yufan Song, Frank~F. Xu, Xiangru Tang, Mingchen Zhuge,
  Jiayi Pan, Yueqi Song, Bowen Li, Jaskirat Singh, Hoang~H. Tran, Fuqiang Li,
  Ren Ma, Mingzhang Zheng, Bill Qian, Yanjun Shao, Niklas Muennighoff, Yizhe
  Zhang, Binyuan Hui, Junyang Lin, and et~al.
\newblock Openhands: An open platform for {AI} software developers as
  generalist agents.
\newblock In \emph{The Thirteenth International Conference on Learning
  Representations, {ICLR} 2025, Singapore, April 24-28, 2025}. OpenReview.net,
  2025.
\newblock \url{https://openreview.net/forum?id=OJd3ayDDoF}.

\bibitem[Wu et~al.(2021)Wu, Xiao, and Zheng]{deepcad}
Rundi Wu, Chang Xiao, and Changxi Zheng.
\newblock Deepcad: {A} deep generative network for computer-aided design
  models.
\newblock In \emph{2021 {IEEE/CVF} International Conference on Computer Vision,
  {ICCV} 2021, Montreal, QC, Canada, October 10-17, 2021}, pages 6752--6762.
  {IEEE}, 2021.
\newblock \doi{10.1109/ICCV48922.2021.00670}.
\newblock \url{https://doi.org/10.1109/ICCV48922.2021.00670}.

\bibitem[Xia et~al.(2026)Xia, Li, Li, Ma, Xu, Liu, Cui, Lin, Ma, Wang, Song,
  and Wei]{sage}
Hongchi Xia, Xuan Li, Zhaoshuo Li, Qianli Ma, Jiashu Xu, Ming{-}Yu Liu, Yin
  Cui, Tsung{-}Yi Lin, Wei{-}Chiu Ma, Shenlong Wang, Shuran Song, and Fangyin
  Wei.
\newblock {SAGE:} scalable agentic 3d scene generation for embodied {AI}.
\newblock In \emph{{IEEE/CVF} Conference on Computer Vision and Pattern
  Recognition, {CVPR} 2026, Denver, CO, USA, June 3-7, 2026}, pages
  22358--22368. Computer Vision Foundation, 2026.
\newblock
  \url{https://openaccess.thecvf.com/content/CVPR2026/html/Xia\_SAGE\_Scalable\_Agentic\_3D\_Scene\_Generation\_for\_Embodied\_AI\_CVPR\_2026\_paper.html}.

\bibitem[Xiang et~al.(2020)Xiang, Qin, Mo, Xia, Zhu, Liu, Liu, Jiang, Yuan,
  Wang, Yi, Chang, Guibas, and Su]{sapien}
Fanbo Xiang, Yuzhe Qin, Kaichun Mo, Yikuan Xia, Hao Zhu, Fangchen Liu, Minghua
  Liu, Hanxiao Jiang, Yifu Yuan, He~Wang, Li~Yi, Angel~X. Chang, Leonidas~J.
  Guibas, and Hao Su.
\newblock {SAPIEN:} {A} simulated part-based interactive environment.
\newblock In \emph{2020 {IEEE/CVF} Conference on Computer Vision and Pattern
  Recognition, {CVPR} 2020, Seattle, WA, USA, June 13-19, 2020}, pages
  11094--11104. Computer Vision Foundation / {IEEE}, 2020.
\newblock \doi{10.1109/CVPR42600.2020.01111}.
\newblock
  \url{https://openaccess.thecvf.com/content\_CVPR\_2020/html/Xiang\_SAPIEN\_A\_SimulAted\_Part-Based\_Interactive\_ENvironment\_CVPR\_2020\_paper.html}.

\bibitem[Xiang et~al.(2025)Xiang, Lv, Xu, Deng, Wang, Zhang, Chen, Tong, and
  Yang]{trellis}
Jianfeng Xiang, Zelong Lv, Sicheng Xu, Yu~Deng, Ruicheng Wang, Bowen Zhang,
  Dong Chen, Xin Tong, and Jiaolong Yang.
\newblock Structured 3d latents for scalable and versatile 3d generation.
\newblock In \emph{{IEEE/CVF} Conference on Computer Vision and Pattern
  Recognition, {CVPR} 2025, Nashville, TN, USA, June 11-15, 2025}, pages
  21469--21480. Computer Vision Foundation / {IEEE}, 2025.
\newblock \doi{10.1109/CVPR52734.2025.02000}.
\newblock
  \url{https://openaccess.thecvf.com/content/CVPR2025/html/Xiang\_Structured\_3D\_Latents\_for\_Scalable\_and\_Versatile\_3D\_Generation\_CVPR\_2025\_paper.html}.

\bibitem[Yin et~al.(2026)Yin, Ge, Wang, Wang, Li, Black, Darrell, Kanazawa, and
  Feng]{viga}
Shaofeng Yin, Jiaxin Ge, Zora~Zhiruo Wang, Chenyang Wang, Xiuyu Li, Michael~J.
  Black, Trevor Darrell, Angjoo Kanazawa, and Haiwen Feng.
\newblock Vision-as-inverse-graphics agent via interleaved multimodal
  reasoning.
\newblock In Paolo Favaro, Zuzana Kukelova, Atsuto Maki, Anna Rohrbach, Konrad
  Schindler, and Federico Tombari, editors, \emph{Computer Vision - {ECCV} 2026
  - 19th European Conference, Malm{\"{o}}, Sweden, September 8-12, 2026,
  Proceedings, Part {XXXV}}, volume 17035 of \emph{Lecture Notes in Computer
  Science}, pages 557--575. Springer, 2026.
\newblock \doi{10.1007/978-3-032-37464-6\_30}.
\newblock \url{https://doi.org/10.1007/978-3-032-37464-6\_30}.

\bibitem[Zeng et~al.(2025)Zeng, Luo, Lin, Tian, Li, Gong, Guo, and
  Ma]{mmcritic}
Gailun Zeng, Ziyang Luo, Hongzhan Lin, Yuchen Tian, Kaixin Li, Ziyang Gong,
  Jianxiong Guo, and Jing Ma.
\newblock {MM-CRITIC:} {A} holistic evaluation of large multimodal models as
  multimodal critique.
\newblock In Christos Christodoulopoulos, Tanmoy Chakraborty, Carolyn Rose, and
  Violet Peng, editors, \emph{Findings of the Association for Computational
  Linguistics: {EMNLP} 2025, Suzhou, China, November 4-9, 2025}, pages
  13603--13630. Association for Computational Linguistics, 2025.
\newblock \doi{10.18653/V1/2025.FINDINGS-EMNLP.733}.
\newblock \url{https://doi.org/10.18653/v1/2025.findings-emnlp.733}.

\bibitem[Zhao et~al.(2026)Zhao, Jia, Je, Tang, Chan, Spedden, Palleschi, Huang,
  Wang, and Zheng]{defectbench3d}
Zhenyu Zhao, Nanshan Jia, Jihyeon Je, Yifu Tang, Alvin Chan, Michael Spedden,
  Michael~V. Palleschi, Sui Huang, Jingshen Wang, and Zeyu Zheng.
\newblock 3d-defectbench: {A} controlled factorial study of vision-language
  model evaluation pipelines for fine-grained 3d generation defects.
\newblock \emph{CoRR}, abs/2607.10826, 2026.
\newblock \doi{10.48550/ARXIV.2607.10826}.
\newblock \url{https://doi.org/10.48550/arXiv.2607.10826}.

\end{thebibliography}

\clearpage
\edef\supplementfirstpage{\the\value{page}}
\clearpage
\setcounter{page}{1}
\renewcommand{\thepage}{S\arabic{page}}
\maketitlesupplementary

\begin{strip}
\input{sections/S_contents}
\end{strip}
\clearpage

\appendix
\nolinenumbers
\startsupplementarycontents
\setcounter{dbltopnumber}{2}
\setcounter{topnumber}{2}
\setcounter{bottomnumber}{0}
\setcounter{totalnumber}{2}
\section{SeeFixBench Construction}
\label{sec:supplementary}

This section details how \paper{} is composed, how defective candidates are generated, how validation cases are admitted through blind human review, and how the five benchmark defects relate to the broader 29-type taxonomy.

\subsection{Case Composition}
\label{sec:supp_composition}

\ifdefined\fullincludegraphics
  \begin{figure}[!htbp]
    \centering
    \let\includegraphics\fullincludegraphics
    \includegraphics[width=\textwidth]{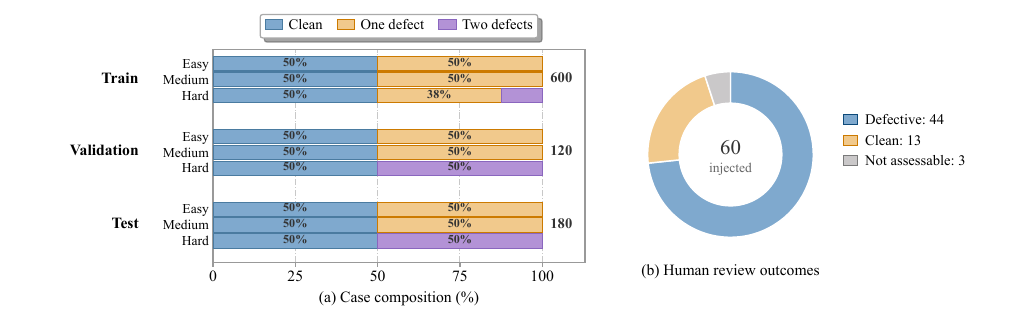}
    \caption{\textbf{Case composition and validation review.}
      (a) Stacked bars show the percentage of clean, one-defect, and two-defect cases within each tier; right labels give the total cases per split.
      (b) Of the 60 injected validation candidates, experts confirmed 44 as defective, judged 13 clean, and marked three not assessable. All 60 original clean controls were confirmed clean.}
    \label{fig:supp_composition}
    \label{fig:supp_review_outcomes}
  \end{figure}
\else
  \begin{figure}[!htbp]
    \centering
    \includegraphics[width=\linewidth]{appendix/composition.pdf}
    \caption{\textbf{Case composition by split and difficulty tier.} Stacked bars show the percentage of clean, one-defect, and two-defect cases within each tier. Right labels give the total cases per split.}
    \label{fig:supp_composition}
  \end{figure}
\fi

We begin by quantifying the benchmark composition. \Cref{fig:supp_composition} shows the original cases of each tier and split, with stacked bars indicating the percentage of clean, one-defect, and two-defect cases.
Easy and Medium inject axis, direction-flip, or part-offset errors; Hard injects axis, anchor, offset, or rotation errors. Every defective Hard case of the validation and test splits combines two defects, whereas a quarter of the defective Hard training cases do.
The 450 defective cases contain 525 defects in total.
To define exposure consistently, two renderings are considered different when their mean absolute RGB difference, normalized to $[0, 1]$, is at least $0.001$ and at least $0.1\%$ of pixels differ by more than $0.02$ in some channel. For cases containing two defects, observed rendering differences are associated with the first defect in the annotation list. Exposure is recorded at the case level, and the evidence-constrained targets follow the resulting exposure annotations.

\subsection{Defect Injection Pipeline}
\label{sec:supp_injection}

After fixing the case distribution, three agents produce and screen the defective candidates of \paper{}. The distribution controller assigns each case a defect type, a difficulty level, and a split, so that the defect types and levels are covered evenly. The injection agent edits the code of the reference program to introduce the assigned defects. The visual agent compares renderings of the reference and the edited program and checks whether the rendered differences correspond to the intended defects, and candidates that fail this check are discarded. All three agents use GPT-6 Astra~\cite{gpt6astra}. \Cref{fig:supp_prompt_injection,fig:supp_prompt_visual} show the prompts of the injection agent and the visual agent.

\begin{figure*}[t]
  \centering
  \captionsetup{skip=5pt}
  \begin{promptbox}
    \small\raggedright
    \textbf{You are the defect-injection agent for a benchmark of articulated 3D programs.}\par\medskip
    \textbf{Reference program:}\par
    \texttt{\footnotesize \{\{reference\_program\}\}}\par\medskip
    \textbf{Assigned defects:}\par
    \texttt{\footnotesize \{\{assigned\_defects\}\}}\par\medskip
    \textbf{Difficulty and observation requirements:}\par
    \texttt{\footnotesize \{\{construction\_requirements\}\}}
    \par\medskip
    Edit the reference program to introduce the assigned defects. Follow the supplied difficulty requirements, including object complexity, the affected parts and joints, and the viewpoints or joint states needed to recognize the discrepancy.
    \par
    Keep the edits focused on the assigned defects. Preserve the remaining geometry, appearance, and articulation. The candidate must remain executable and renderable under the prescribed observation protocol.
    \par
    \textbf{Return:}\par
    \begin{tiopromptoutputs}
      \item The complete edited candidate program.
      \item A change record identifying each defect, the affected part or joint, and the edited code or parameter.
      \item The observations expected to reveal each defect.
      \item A concise explanation of how the candidate meets the assigned difficulty requirements.
    \end{tiopromptoutputs}
  \end{promptbox}
  \caption{\textbf{Prompt of the injection agent.} The agent edits a reference program to introduce the assigned defects under the specified difficulty and observation requirements. It returns the candidate, a change record, and the observations expected to reveal each defect.}
  \label{fig:supp_prompt_injection}
\end{figure*}

\begin{figure*}[t]
  \centering
  \captionsetup{skip=5pt}
  \begin{promptbox}
    \small\raggedright
    \textbf{You are the visual-inspection agent for a benchmark of articulated 3D programs.}\par\medskip
    \textbf{Assigned defects:}\par
    \texttt{\footnotesize \{\{assigned\_defects\}\}}\par\medskip
    \textbf{Difficulty and observation requirements:}\par
    \texttt{\footnotesize \{\{construction\_requirements\}\}}\par\medskip
    \textbf{Paired reference and candidate renderings, labeled by viewpoint and joint state:}\par
    \texttt{\footnotesize \{\{paired\_renderings\}\}}
    \par\medskip
    First inspect the reference renderings. Check whether the object is rendered correctly and whether its visible structure and articulation provide a usable comparison.
    \par
    Then compare the candidate with the reference at matched viewpoints and joint states. For each assigned defect, determine whether the visible discrepancy matches the intended defect, identify the affected part or joint, and record the observations that reveal it.
    \par
    Assess whether the case meets the supplied difficulty requirements. Record any unintended discrepancy or rendering problem.
    \par
    \textbf{Return:}\par
    \begin{tiopromptoutputs}
      \item Your assessment of the reference.
      \item Your assessment of each assigned defect, citing its supporting observation IDs.
      \item Your assessment of the assigned difficulty.
      \item A recommendation to accept or revise the candidate, with a concise reason.
    \end{tiopromptoutputs}
  \end{promptbox}
  \caption{\textbf{Prompt of the visual agent.} The agent compares paired reference and candidate renderings at matched viewpoints and joint states. It checks the assigned defects and difficulty, cites supporting observation IDs, and recommends accepting or revising the candidate.}
  \label{fig:supp_prompt_visual}
\end{figure*}

\subsection{Validation Case Review}
\label{sec:supp_human_review}

Following automated injection and screening, we first collected a small batch for human spot-checking and proceeded to large-scale collection after approval. After collection, two human experts reviewed each of the 120 validation cases independently, without access to the injection record, and cross-checked their judgments. Each candidate was judged clean, defective, or not assessable. \Cref{fig:supp_review_outcomes} compares the final judgments with the construction labels, and \cref{fig:supp_review} shows the instructions given to the experts. The 16 defective candidates that the experts did not confirm are excluded from the main \paper{} validation and repair analyses, which leaves 104 validation cases, with 39 Easy, 35 Medium, and 30 Hard.

\ifdefined\fullincludegraphics
\else
  \begin{figure}[t]
    \centering
    \captionsetup{skip=5pt}
    \input{figures/appendix/human_review}
  \end{figure}
\fi

\begin{figure}[t]
  \centering
  \captionsetup{skip=5pt}

  \setlength{\fboxsep}{6pt}
  \setlength{\fboxrule}{0.4pt}

  \fbox{%
    \parbox{%
      \dimexpr\linewidth-2\fboxsep-2\fboxrule\relax
    }{%
      \footnotesize
      \raggedright

      \textbf{Inspect and compare.}\par
      \smallskip

      Observe the motion first, then compare the
      reference and candidate. All images are actual
      renderings at rest, midpoint, and joint-limit
      states. First make a judgment using only the
      initial viewpoint, then expand the joint states
      and supplementary viewpoints as needed.

      \par\medskip
      \textbf{Choose one judgment.}\par
      \smallskip

      \textbf{Easy:} The problem is visible at a glance.\par

      \textbf{Medium:} The problem can be confirmed
      through careful comparison or reasoning.\par

      \textbf{Hard:} Confirming the problem requires
      a supplementary viewpoint or identifying a
      subtle difference.\par

      \textbf{Clean:} No problem found / normal.\par

      \textbf{Invalid:} Unable to judge, or a problem
      with the display.\par

      \smallskip
      If no problem is found, choose Clean; do not guess.

      \par\medskip
      \textbf{Record the evidence.}\par
      \smallskip

      Enter your reviewer identifier and describe the
      specific part, state, and visual evidence
      supporting your judgment. Export the completed
      judgments as JSONL and return the file to
      the coordinator.
    }%
  }

  \caption{\textbf{Instructions for the human review.}
    English translation of the review-page guidance
    and response options.}
  \label{fig:supp_review}
\end{figure}

\subsection{Defect Observation Taxonomy}
\label{sec:appendix_taxonomy}

\begin{figure}[!htbp]
  \centering
  \ifdefined\fullincludegraphics
    \let\includegraphics\fullincludegraphics
    \includegraphics[width=\textwidth]{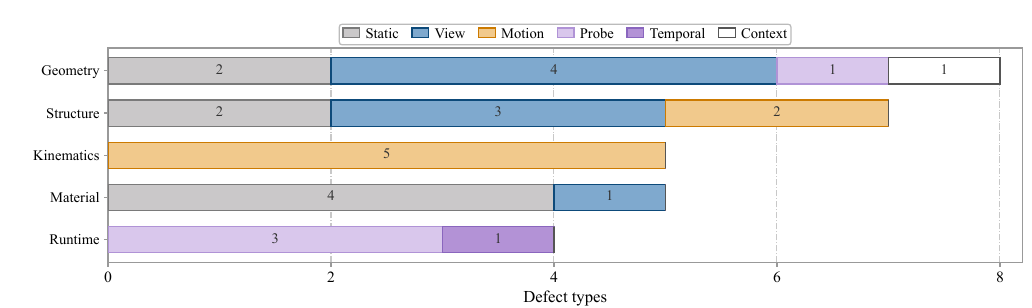}
  \else
    \includegraphics[width=\linewidth]{appendix/taxonomy_counts.pdf}
  \fi
  \caption{\textbf{The extended taxonomy by layer and observation requirement.} The numbers inside the segments indicate the number of defect types for each
layer--observation requirement combination.}
  \label{fig:supp_taxonomy_counts}
\end{figure}

Beyond the five injected benchmark types, \cref{fig:supp_taxonomy_counts} counts all 29 taxonomy types by layer and observation requirement, and \cref{tab:taxonomy_full} lists each type with its layer and requirement. A check mark identifies one of the five types injected by the benchmark. The requirement specifies what must be observed to expose a defect: kinematic defects are never static-visible, while three of the four runtime defects require a probe and the fourth requires observation over time.

To assess construction beyond the benchmark subset, agents assign defect categories, difficulty levels, and dataset splits, modify the reference code, and inspect whether the rendered discrepancies correspond to the intended defects. The manual assessment of 87 samples, one for each defect type and difficulty level, concerns this extended taxonomy.

\section{Verifier Training}
\label{sec:supp_setup}

This section complements the main experimental setup with the LoRA and bootstrap implementation details, followed by the exact diagnostic, localization, evidence-support, and status metrics used for evaluation.

\subsection{Training Configuration}
\label{sec:supp_impl}

We first specify the implementation details omitted from the main paper. LoRA uses zero dropout and adapts the attention query, key, value, and output projections, and gradients are clipped to norm 1.0. Status-accuracy intervals use 1,000 source-object bootstrap samples, retaining all cases of each sampled object.

\subsection{Diagnostic Evaluation Metrics}
\label{sec:supp_scoring}
We define diagnostic scoring on the admitted validation set, which contains 60 \textsc{pass} and 44 \textsc{fail} targets, with no \textsc{uncertain} positives. Under the five-category Macro-F1 rule in \cref{sec:setup}, Easy and Medium have three positive categories each, and Hard has two, giving ceilings of 60\%, 60\%, and 40\%. Joint-localization micro-F1 requires exact category and joint-ID matches, excluding cases with a given target joint or only one available joint. Invalid outputs count as missed F1 targets; their frequency is reported separately.

For evidence-based metrics, support uses the matching and citation requirements in \cref{sec:setup}. Findings sharing category, joint, and parts are merged, combining citations. The metric is undefined if no finding is predicted. We also report defects invisible in all input images and whether predictions persist after removing images that reveal them. Category-level correction, localization, and iteration stability are reported in \cref{sec:supp_repair,sec:supp_loop_stability}.

Status metrics use the 60 clean cases for clean false-fail and pass rates and the 44 defective cases for false-pass rate. Abstention is the fraction of predictions marked \textsc{uncertain}. Uncertain recall is undefined because validation targets contain no uncertain positives; this split cannot establish abstention ability.

\section{Repair Robustness}
\label{sec:supp_feedback}

This section specifies the controlled repair protocol and feedback conditions, then breaks down recovery and loop stability, tests sensitivity to the coding model, and reports the alternative \benchmarksplit{} evaluation separately.

\subsection{Controlled Repair Protocol}
\label{sec:supp_repair_inputs}

The repair inputs and stopping interface are held fixed across conditions. In every condition, the coding model receives the current candidate program, in which numeric geometry arrays are replaced by fixed placeholders that it may not edit, the paired reference and candidate renderings of every observation in the fixed scan, the verification section of the condition, and its previous attempts. It returns either a set of exact-match text edits or a decision to stop; a stop decision does not imply correctness. Reference source code and the results of the independent correctness tests are never shown to the coding model or to a verifier. Because all conditions supply the same images, they differ only in the verification section.

\subsection{Verifier Feedback Regimes}
\label{sec:supp_feedback_conditions}

Holding those inputs fixed, the conditions vary only the verification section. Without a verifier, this section is empty and the attempt ends when the coding model stops or after three iterations. Pixel-difference feedback lists, for every observation, whether the candidate rendering differs from the reference by more than a threshold fitted on the training split, together with the difference value; it names no defect, part, or joint. The zero-shot and trained visual verifiers receive the verifier prompt of \cref{sec:training} with either the reference and candidate images at rest or the complete fixed scan, and their validated verdict, including the findings and the observations each finding cites, forms the verification section; an invalid verdict is reported as \textsc{uncertain}. Zero-shot Qwen3.8-27B is the coding model itself acting as a verifier, with thinking enabled. The ground-truth condition builds findings from the injection record for every injected defect that still fails the correctness tests, including defects that no observation exposes, and cites the exposing observations when the exposure record provides them and all candidate observations otherwise; it therefore uses privileged information and serves as an upper bound on the value of feedback.

For all generator-based conditions, Qwen3.8-27B is served in FP8 precision. In the code given to the coding model, large numeric geometry arrays are replaced by fixed placeholders that the coding model may not edit. Generator calls that exhaust the token budget or time out are rerun once, and remaining failures count as unsuccessful attempts.

\ifdefined\fullincludegraphics
  \providecommand{\taxrow}[3]{%
  {\path{#1}} & #2 & #3\\%
}

\begin{table*}[t]
  \centering
  \caption{\textbf{Extended defect taxonomy.}
  S: static; V: viewpoint; M: motion; P: probe;
  T: temporal; C: context.
  Checkmarks identify the five injected benchmark types.}
  \label{tab:taxonomy_full}

  \scriptsize
  \setlength{\tabcolsep}{3pt}
  \renewcommand{\arraystretch}{1.15}

  \begin{tabularx}{\textwidth}
    {@{}*{5}{>{\raggedright\arraybackslash}X}@{}}
    \toprule
    \textbf{Geometry} &
    \textbf{Structure} &
    \textbf{Kinematics} &
    \textbf{Material} &
    \textbf{Runtime} \\
    \midrule

    \begin{minipage}[t]{\linewidth}
      \vspace{0pt}
      \setlength{\tabcolsep}{0.5pt}
      \begin{tabular}{@{}p{0.72\linewidth}cc@{}}
        \textbf{Defect} & \textbf{Req.} & \textbf{B.}\\
        \cmidrule(lr){1-3}
        \taxrow{thin_sheet}{V}{}
        \taxrow{open_volume}{P}{}
        \taxrow{self_intersection}{V}{}
        \taxrow{global_scale}{C}{}
        \taxrow{anisotropic_scale}{S}{}
        \taxrow{missing_part}{S}{}
        \taxrow{duplicate_part}{V}{}
        \taxrow{missing_bevel}{V}{}
      \end{tabular}
    \end{minipage}
    &
    \begin{minipage}[t]{\linewidth}
      \vspace{0pt}
      \setlength{\tabcolsep}{0.5pt}
      \begin{tabular}{@{}p{0.72\linewidth}cc@{}}
        \textbf{Defect} & \textbf{Req.} & \textbf{B.}\\
        \cmidrule(lr){1-3}
        \taxrow{wrong_parent}{M}{}
        \taxrow{pivot_offset}{M}{}
        \taxrow{part_offset}{S}{$\checkmark$}
        \taxrow{part_rotation}{S}{$\checkmark$}
        \taxrow{symmetry_break}{V}{}
        \taxrow{interpenetration}{V}{}
        \taxrow{floating}{V}{}
      \end{tabular}
    \end{minipage}
    &
    \begin{minipage}[t]{\linewidth}
      \vspace{0pt}
      \setlength{\tabcolsep}{0.5pt}
      \begin{tabular}{@{}p{0.72\linewidth}cc@{}}
        \textbf{Defect} & \textbf{Req.} & \textbf{B.}\\
        \cmidrule(lr){1-3}
        \taxrow{joint_axis}{M}{$\checkmark$}
        \taxrow{joint_type}{M}{}
        \taxrow{joint_range}{M}{}
        \taxrow{joint_anchor}{M}{$\checkmark$}
        \taxrow{direction_flip}{M}{$\checkmark$}
      \end{tabular}
    \end{minipage}
    &
    \begin{minipage}[t]{\linewidth}
      \vspace{0pt}
      \setlength{\tabcolsep}{0.5pt}
      \begin{tabular}{@{}p{0.72\linewidth}cc@{}}
        \textbf{Defect} & \textbf{Req.} & \textbf{B.}\\
        \cmidrule(lr){1-3}
        \taxrow{basecolor_as_rough}{S}{}
        \taxrow{metalness}{S}{}
        \taxrow{tiling_scale}{S}{}
        \taxrow{emissive}{S}{}
        \taxrow{normal_map}{V}{}
      \end{tabular}
    \end{minipage}
    &
    \begin{minipage}[t]{\linewidth}
      \vspace{0pt}
      \setlength{\tabcolsep}{0.5pt}
      \begin{tabular}{@{}p{0.72\linewidth}cc@{}}
        \textbf{Defect} & \textbf{Req.} & \textbf{B.}\\
        \cmidrule(lr){1-3}
        \taxrow{triangle_budget}{P}{}
        \taxrow{draw_calls}{P}{}
        \taxrow{missing_dispose}{P}{}
        \taxrow{tick_missing_or_phase}{T}{}
      \end{tabular}
    \end{minipage}
    \\
    \bottomrule
  \end{tabularx}
\end{table*}

\else
\begin{table}[!htbp]
  \centering
  \setlength{\tabcolsep}{2pt}
  \caption{\textbf{Extended defect taxonomy.} S: static; V: viewpoint; M: motion; P: probe; T: temporal; C: context. Checkmarks identify the five injected benchmark types.}
  \label{tab:taxonomy_full}
  \footnotesize
  \begin{tabular}{@{}l l l c@{}}
    \toprule
    Layer & Defect type & Req. & Bench. \\
    \midrule
    Geometry & \texttt{thin\_sheet} & V & \\
     & \texttt{open\_volume} & P & \\
     & \texttt{self\_intersection} & V & \\
     & \texttt{global\_scale} & C & \\
     & \texttt{anisotropic\_scale} & S & \\
     & \texttt{missing\_part} & S & \\
     & \texttt{duplicate\_part} & V & \\
     & \texttt{missing\_bevel} & V & \\
    \midrule
    Structure & \texttt{wrong\_parent} & M & \\
     & \texttt{pivot\_offset} & M & \\
     & \texttt{part\_offset} & S & \checkmark \\
     & \texttt{part\_rotation} & S & \checkmark \\
     & \texttt{symmetry\_break} & V & \\
     & \texttt{interpenetration} & V & \\
     & \texttt{floating} & V & \\
    \midrule
    Kinematics & \texttt{joint\_axis} & M & \checkmark \\
     & \texttt{joint\_type} & M & \\
     & \texttt{joint\_range} & M & \\
     & \texttt{joint\_anchor} & M & \checkmark \\
     & \texttt{direction\_flip} & M & \checkmark \\
    \midrule
    Material & \texttt{basecolor\_as\_rough} & S & \\
     & \texttt{metalness} & S & \\
     & \texttt{tiling\_scale} & S & \\
     & \texttt{emissive} & S & \\
     & \texttt{normal\_map} & V & \\
    \midrule
    Runtime & \texttt{triangle\_budget} & P & \\
     & \texttt{draw\_calls} & P & \\
     & \texttt{missing\_dispose} & P & \\
     & \texttt{tick\_missing\_or\_phase} & T & \\
    \bottomrule
  \end{tabular}
\end{table}
\fi

\subsection{Defect Recovery Analysis}
\label{sec:supp_repair}

\begin{figure}[!htbp]
  \centering
  \includegraphics[width=\linewidth]{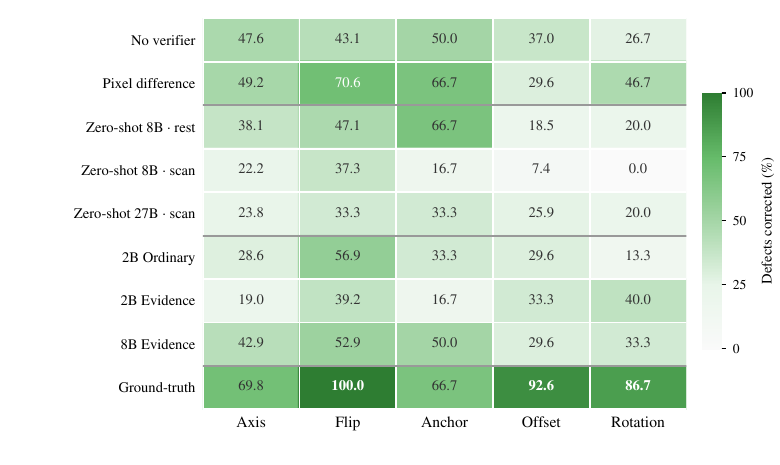}
  \caption{\textbf{Defect correction with Qwen3.8-27B.} Cells give mean percentages across three runs per verifier on 44 defective cases. Anchor and rotation occur only on Hard. Gold supplies ground-truth diagnoses; scan denotes the fixed scan.}
  \label{fig:supp_defect_recovery}
\end{figure}

Repair outcomes are disaggregated by defect type and localization quality.
\Cref{fig:supp_defect_recovery,tab:repair_breakdown} report means over the three Qwen3.8-27B runs of each row in \cref{tab:repair}. Fixed verifiers use three coding-model repetitions; trained verifiers use one run per training seed. Each heatmap cell gives the share of injected defects of that type eliminated by the final program; anchor and rotation defects occur only on Hard. Loc.\ is the share of verifier findings naming a correct defect category and part. Iter.\ and Tokens count generator calls and generated tokens per attempt, as in the main table.

\begin{figure*}[!htbp]
  \centering
  \includegraphics[width=\linewidth]{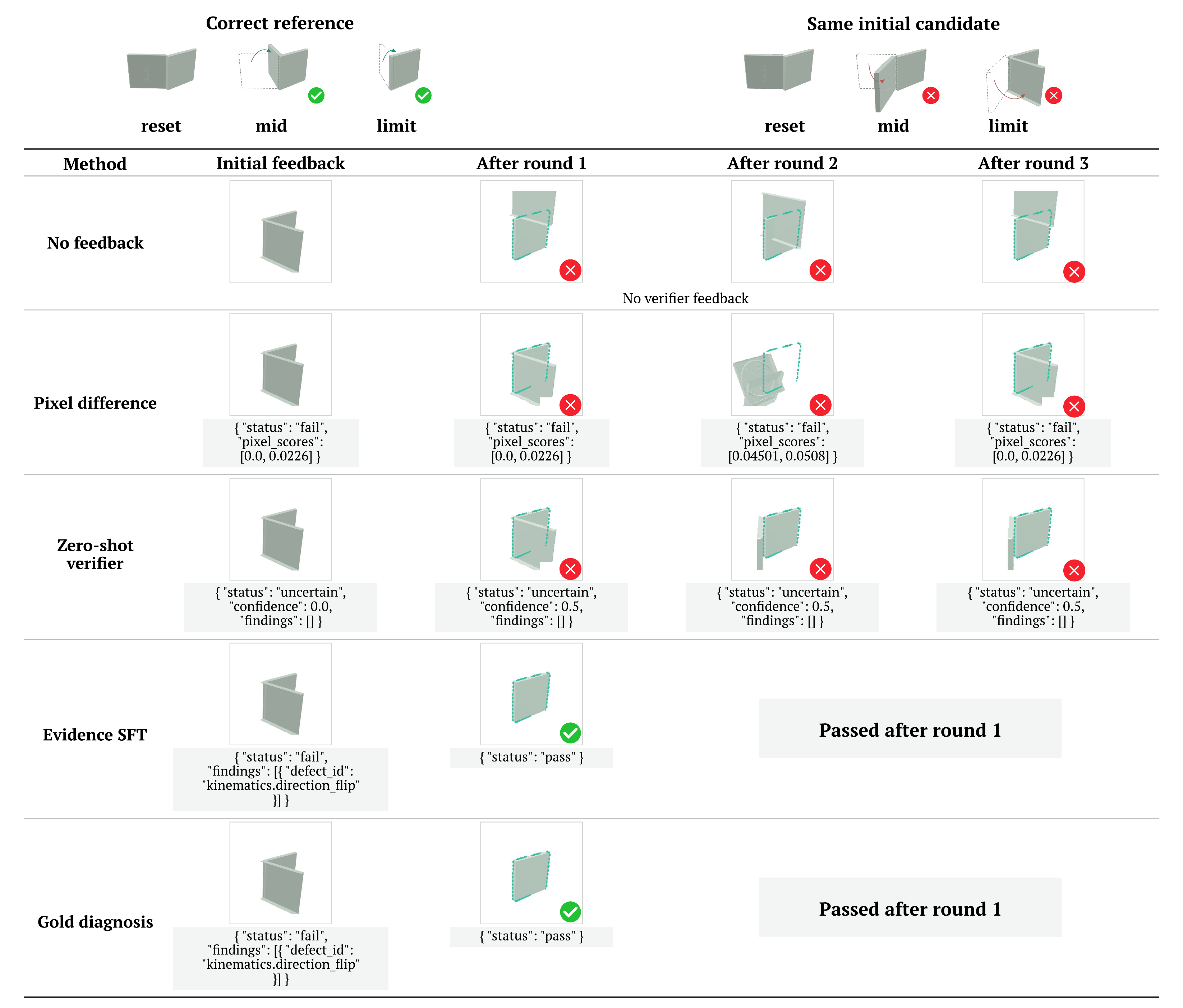}
  \caption{\textbf{Round-by-round repair comparison under different feedback conditions.} All conditions start from the same defective candidate with a direction-flip defect (\texttt{kinematics.direction\_flip}). \textit{Top:} The reference program shows the expected articulation behavior, while the initial candidate exhibits reversed joint motion at \texttt{mid} and \texttt{limit} states. \textit{Rows:} Each row shows one feedback condition's repair trajectory. \textbf{No feedback} modifies the program without verification guidance but fails to correct the defect after three rounds. \textbf{Pixel difference} reports visual discrepancy scores but does not identify the defect type; scores fluctuate without consistent improvement. \textbf{Zero-shot verifier} returns \textsc{uncertain} with empty findings, providing no actionable diagnosis. \textbf{Evidence SFT} and \textbf{Gold diagnosis} both identify the direction-flip defect in the initial feedback, enabling the coding model to correct the error in a single round. Dashed outlines indicate the reference pose.}
  \label{fig:supp_repair_rounds}
\end{figure*}

To understand how different feedback mechanisms affect the repair process, we select a representative kinematic defect case and visualize the round-by-round repair outcomes under all five feedback conditions. As shown in \cref{fig:supp_repair_rounds}, every condition starts from the same initial candidate containing a joint direction-flip defect (\texttt{kinematics.direction\_flip}). In the reference program, the joint moves from the \texttt{reset} state to \texttt{mid} and \texttt{limit} states with the part rotating in the expected direction; the initial candidate exhibits reversed motion at \texttt{mid} and \texttt{limit}, failing the correctness check.

Different feedback conditions exhibit distinct repair behaviors.
\textbf{No feedback:} Without verifier feedback, the coding model modifies the program across three repair rounds but never restores the correct joint motion direction, leaving the candidate in a failed state throughout. This shows that relying solely on the model's understanding of the program and rendered outputs does not guarantee accurate localization and elimination of kinematic defects.
\textbf{Pixel difference:} Pixel-difference feedback provides reference-to-candidate discrepancy scores at each observation state but does not identify defect types or repair directions. As shown in \cref{fig:supp_repair_rounds}, both the initial feedback and the round-1 verification return \textsc{fail} with pixel scores $[0.0, 0.0226]$. After round~2, the scores increase to $[0.04501, 0.0508]$, indicating that the edit enlarged the visual discrepancy. After round~3, the scores return to $[0.0, 0.0226]$ but the program still fails verification. This case illustrates that pixel difference reflects the degree of inconsistency between the candidate and reference but cannot tell the coding model which kinematic relationship is wrong or ensure correct repair direction.
\textbf{Zero-shot verifier:} Unlike pixel-difference feedback, the zero-shot verifier must directly identify program defects and produce diagnostic findings. In this case, the verifier returns \textsc{uncertain} with confidence 0.0 and an empty findings list at the initial stage. In subsequent rounds, confidence rises to 0.5 but the status remains \textsc{uncertain} with no findings. Without actionable defect localization, the coding model fails to resolve the original direction-flip error across all repair attempts. This demonstrates that an uncertain visual judgment without specific defect diagnosis does not constitute effective repair guidance.
\textbf{Evidence SFT and Gold diagnosis:} Both conditions accurately identify the direction-flip defect in this case, explicitly returning \texttt{defect\_id: kinematics.direction\_flip} in the initial feedback. With this diagnosis, the coding model restores the correct joint motion direction after a single edit, changing the candidate status from \textsc{fail} to \textsc{pass} and concluding the repair.

\begin{table}[!htbp]
  \centering
  \ifdefined\fullincludegraphics
    \normalsize
    \renewcommand{\arraystretch}{1.2}
    \setlength{\tabcolsep}{7pt}
  \else
    \footnotesize
    \setlength{\tabcolsep}{2.5pt}
  \fi
  \caption{\textbf{Repair success, localization, and cost with Qwen3.8-27B.} Means over the same three runs per verifier as \cref{fig:supp_defect_recovery}. Success and Loc.\ are percentages; Iter.\ and Tokens count generator calls and generated tokens per attempt.}
  \label{tab:repair_breakdown}
  \begin{tabular}{@{}lcccc@{}}
    \toprule
    Verifier & Succ. $\uparrow$ & Loc.\ $\uparrow$ & Iter. & Tok. (k) \\
    \midrule
    No verifier & 37.1 & -- & 1.6 & 27.6 \\
    Pixel difference & 47.7 & -- & 1.5 & 27.0 \\
    Zero-shot 8B, rest & 36.4 & -- & 1.3 & 21.2 \\
    Zero-shot 8B, scan & 24.2 & -- & 1.6 & 22.6 \\
    Zero-shot 27B, scan & 24.2 & 5.5 & 1.4 & 20.4 \\
    2B Ordinary & 37.9 & 33.7 & 1.5 & 23.4 \\
    2B Evidence & 31.1 & 37.4 & 1.3 & 19.4 \\
    8B Evidence & 43.2 & 37.4 & 1.4 & 20.2 \\
    Gold & 85.6 & 100.0 & 1.2 & 16.0 \\
    \bottomrule
  \end{tabular}
\end{table}

This case illustrates that pixel-difference feedback primarily signals visual inconsistency, the zero-shot verifier fails to produce effective diagnosis in this instance, and Evidence SFT translates observed visual evidence into specific defect categories with explicit direction for subsequent code modification.

\subsection{Repair-Loop Stability}
\label{sec:supp_loop_stability}

We next assess whether the same repair runs improve monotonically and preserve geometry. \Cref{tab:repair_cost} reports loop stability: Non-impr.\ is the share of applied patches that do not increase the checker score, and Osc.\ is the share that return to an earlier program. Inv.\ is the share of geometric invariants satisfied by the final program, checking per-part bounding-box IoU and Chamfer distance at every prescribed joint state.

\begin{table}[!htbp]
  \centering
  \ifdefined\fullincludegraphics
  \else
    \setlength{\tabcolsep}{3pt}
  \fi
  \caption{\textbf{Stability of the repair loop by verifier for the Qwen3.8-27B runs.} Non-impr.\ and Osc.\ report patches that do not improve the checker score and patches that return to an earlier program; Inv.\ reports geometric invariants satisfied by the final program. Entries are percentages averaged over three runs per verifier.}
  \label{tab:repair_cost}
  \ifdefined\fullincludegraphics
    \normalsize
    \renewcommand{\arraystretch}{1.2}
    \setlength{\tabcolsep}{8pt}
  \else
    \footnotesize
  \fi
  \begin{tabular}{@{}lccc@{}}
    \toprule
    Verifier & Non-impr.\ $\downarrow$ & Osc.\ $\downarrow$ & Inv.\ $\uparrow$ \\
    \midrule
    No verifier & 65.8 & 13.0 & 83.5 \\
    Pixel difference & 60.8 & 9.2 & 87.9 \\
    Zero-shot 8B, rest & 59.8 & 14.7 & 83.8 \\
    Zero-shot 8B, scan & 71.5 & 16.5 & 80.8 \\
    Zero-shot 27B, scan & 74.1 & 14.0 & 80.1 \\
    2B Ordinary & 73.4 & 20.0 & 83.2 \\
    2B Evidence & 58.8 & 15.8 & 84.2 \\
    8B Evidence & 70.0 & 18.0 & 85.0 \\
    Gold & 36.0 & 1.6 & 96.7 \\
    \bottomrule
  \end{tabular}
\end{table}

Across the three fine-tuned verifier conditions in \cref{tab:repair}, the analysis comprises 396 completed attempts in total ($3\times44\times3$). Three attempts still ended in a generator error after the single allowed rerun; these remain in the denominator and count as failures.

\subsection{Supplementary Repair Evaluations}
\label{sec:supp_additional_repair}

\paragraph{Sensitivity to coding-model choice.}
\label{sec:supp_k3}
To check whether the gap between no feedback and ground-truth diagnoses depends on the coding model, we repeat three conditions of \cref{tab:repair} with Kimi K3~\cite{kimik3} as the coding model. API usage limits allowed one run per condition on the 44 defective validation cases, so the other verifiers were not run with Kimi K3. \Cref{tab:supp_k3} shows that ground-truth diagnoses raise success from 38.6\% to 77.3\%, a gap of 38.6 points compared with 48.5 points for Qwen3.8-27B. Pixel-difference feedback gives a smaller gain than with Qwen3.8-27B, and a single run cannot separate this gain from run-to-run variation.

\begin{table}[t]
  \centering
  \ifdefined\fullincludegraphics
    \normalsize
    \renewcommand{\arraystretch}{1.2}
    \setlength{\tabcolsep}{9pt}
  \else
    \footnotesize
    \setlength{\tabcolsep}{3pt}
  \fi
  \caption{\textbf{Repair with Kimi K3 as the coding model.} Each condition uses the 44 defective validation cases in one run. Differences from no verifier are in percentage points.}
  \label{tab:supp_k3}
  \begin{tabular}{@{}lcc@{}}
    \toprule
    Verifier & Success (\%) $\uparrow$ & vs.\ none (pp) \\
    \midrule
    No verifier & 38.6 & -- \\
    Pixel difference & 43.2 & +4.5 \\
    Ground-truth diagnosis & 77.3 & +38.6 \\
    \bottomrule
  \end{tabular}
\end{table}

\paragraph{Alternative-split evaluation.}
\label{sec:supp_alternative_split}
\begin{figure}[t]
  \centering
  \includegraphics[width=\columnwidth]{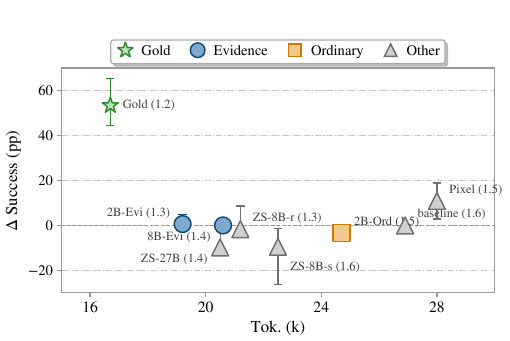}
  \caption{\textbf{Repair on \benchmarksplit{}.} The 58 exposed injected cases use this split's own labels and verifiers. Each point shows $\Delta$\,Success (pp) vs.\ token cost, with error bars for reported intervals and labels indicating iteration count.}
  \label{fig:supp_repair_v1}
\end{figure}

\benchmarksplit{} provides an alternative evaluation split of \paper{} that shares the object assignments but uses a different label policy. \Cref{fig:supp_repair_v1} reports repair on \benchmarksplit{}, separately from \paper{} in \cref{tab:repair}. Both retain the original 600/120/180 case assignments and source-object separation. The \benchmarksplit{} repair subset contains 58 of the 60 injected validation cases, excluding two with no exposing observation, one Medium and one Hard. Fourteen of these 58 cases are quarantined in \paper{}, leaving the 44 cases used in the main repair experiment. The distinction is in admission and label policy, not a new random partition of objects.

\ifdefined\fullincludegraphics
  \begin{figure}[t]
    \centering
    \let\includegraphics\fullincludegraphics
    \includegraphics[width=\textwidth]{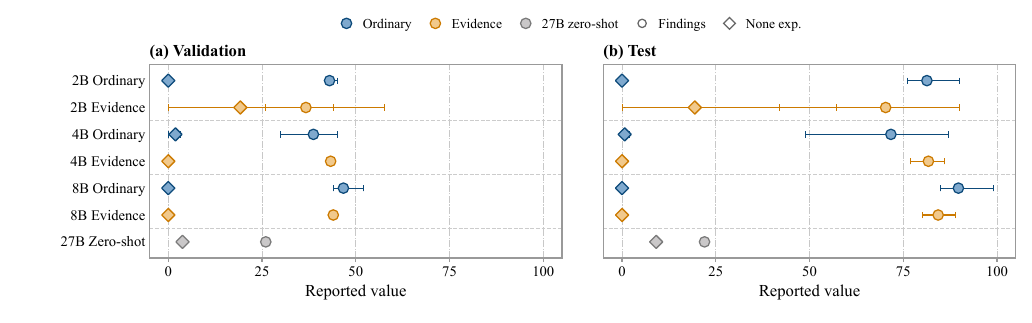}
    \caption{\textbf{Finding production and findings on cases without exposing observations.} Points show means over three seeds; horizontal bars span minimum to maximum. The 27B zero-shot model uses one run (no bars). Circle markers denote Findings; diamonds denote None expressed (\%).}
    \label{tab:supp_recognition_production}
  \end{figure}
\else
  \begin{figure}[t]
    \centering
    \includegraphics[width=0.48\textwidth]{appendix/recognition_production.pdf}
    \caption{\textbf{Finding production and findings on cases without exposing observations.} Points show means over three seeds; horizontal bars span minimum to maximum. The 27B zero-shot model uses one run (no bars). Circle markers denote Findings; diamonds denote None expressed (\%).}
    \label{tab:supp_recognition_production}
  \end{figure}
\fi

Under this alternative label policy, clean targets in \benchmarksplit{} are \textsc{uncertain}, whereas \paper{} certifies them as \textsc{pass} under the complete frozen scan. Fine-tuned verifiers use the corresponding dataset's supervision. \Cref{fig:supp_repair_v1} uses the repair protocol and metric definitions of \cref{tab:repair}.

\section{OpenHands Repair Evaluation}
\label{sec:supp_openhands}

This section reports a separate OpenHands repair experiment and covers its protocol, feedback conditions, repair outcomes, clean-program safety, physical-parameter recovery, cost, and failure handling. The experiment uses the API coding models \texttt{qwen3.8-flash}~\cite{qwen38_flash} and \texttt{gpt-6.1-terra} with OpenHands SDK 1.62.0~\cite{openhands,openhands_sdk}. It uses the same 44 admitted defective \paper{} validation cases as the main repair experiment (19 Easy, 15 Medium, and 10 Hard), each from a distinct source object. Each coding model is evaluated under eight feedback conditions with three generator repetitions per case, giving 132 attempts per condition and 2,112 completed attempts in total.

\ifdefined\fullincludegraphics
  \begin{figure}[t]
    \centering
    \let\includegraphics\fullincludegraphics
    \includegraphics[width=\textwidth]{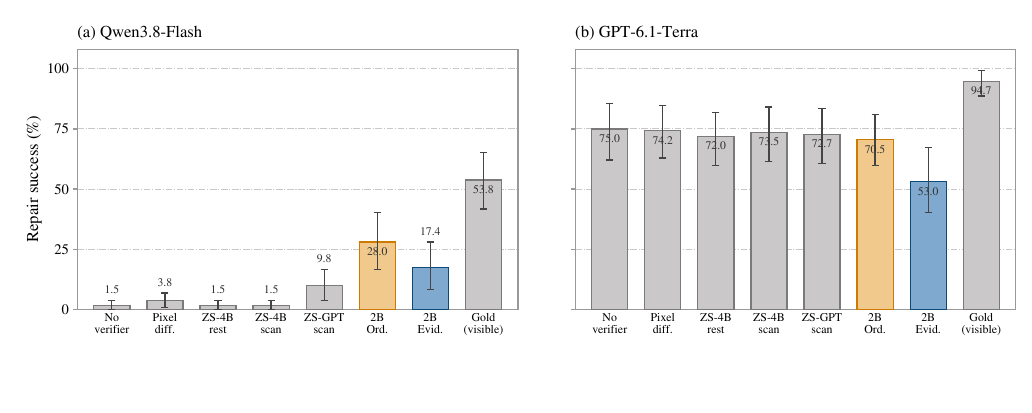}
    \caption{\textbf{OpenHands repair success by coding model.} Bars and whiskers give success percentages and 95\% source-object bootstrap intervals over 44 cases with three repetitions (132 attempts per condition). ZS denotes zero-shot. Trained verifiers use one fixed 2B seed. Gold supplies visible diagnoses only.}
    \label{fig:supp_openhands}
  \end{figure}
\else
  \begin{figure}[htbp]
    \centering
    \includegraphics[width=0.95\linewidth]{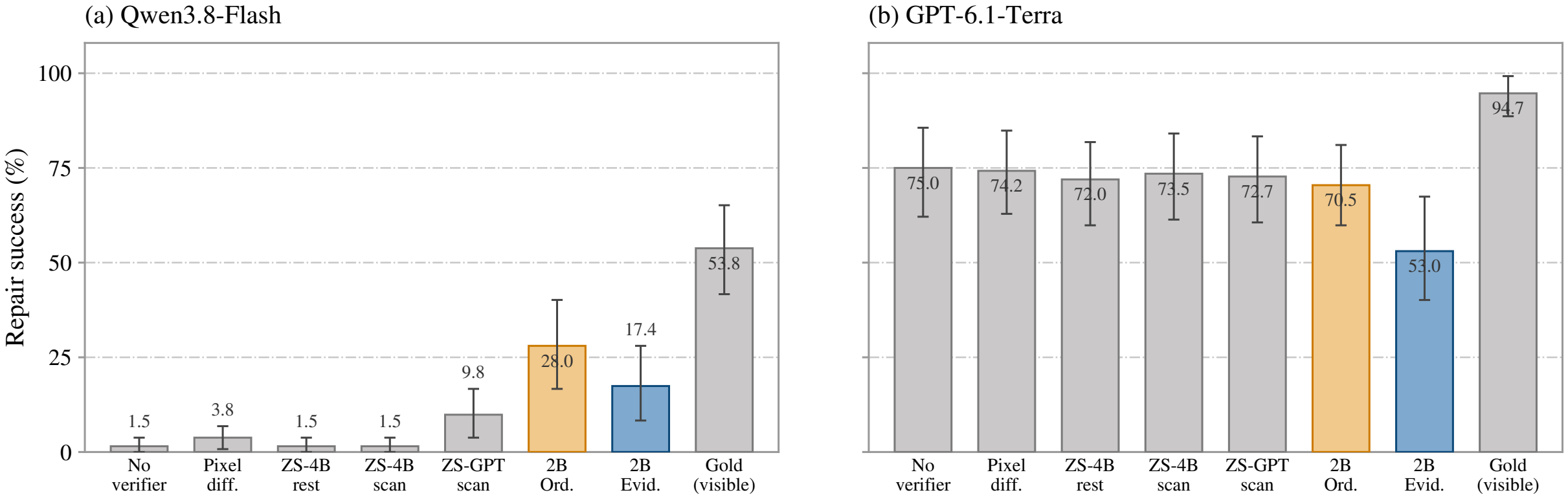}
    \caption{\textbf{OpenHands repair success by coding model.} Bars and whiskers give success percentages and 95\% source-object bootstrap intervals over 44 cases with three repetitions (132 attempts per condition). ZS denotes zero-shot. Trained verifiers use one fixed 2B seed. Gold supplies visible diagnoses only.}
    \label{fig:supp_openhands}
  \end{figure}
\fi

\subsection{OpenHands Inputs and Stopping Rules}
\label{sec:supp_openhands_protocol}
The common OpenHands inputs and generator settings are described below. Qwen thinking is disabled and GPT reasoning effort is set to none; each generator call allows at most 8,192 output tokens. The agent accesses the current candidate source through bounded reads by offset or literal query and submits source edits. Every condition supplies the same complete paired reference and current-candidate scan: four images for Easy, six for Medium, and twelve for Hard. Candidates are rendered again after edits with framing fixed to the reference. Initial renderings match the frozen inputs in all 44 cases, and the input audits cover all 2,112 attempts.

Within those common inputs, each attempt allows at most three repair submissions and ten total agent steps; the step limit can end an attempt before three submissions. Without a verifier, the attempt continues to the submission or step limit. In the other conditions, a verifier \textsc{pass} or an agent decision to finish can also stop repair. Independent correctness checks never supply feedback or trigger stopping. Final success requires every checked part to satisfy bbox IoU $\geq 0.9$ and surface Chamfer distance $\leq 5$\,mm at rest and at each joint's prescribed zero, midpoint, and limit states, together with the required part set and reference-bounded triangle and draw-call counts. A verifier \textsc{pass} alone is not success.

\subsection{Feedback Conditions and Repair Success}
\label{sec:supp_openhands_feedback}

Holding the repair protocol fixed, we compare no verifier, pixel difference, zero-shot Qwen3-VL-4B at rest and with the fixed scan, zero-shot GPT-6.1-Terra with the fixed scan, the 2B Ordinary and Evidence verifiers, and a visible-evidence Gold condition. The at-rest verifier receives only the first rest image pair, with its history and citation indices adjusted; the coding model receives the complete scan. GPT-6.1-Terra is the fixed-scan API verifier for both coding models, with temperature zero and reasoning effort set to none. The pixel threshold is zero, calibrated on \paper{} training data. Ordinary and Evidence use \paper{} checkpoints from training seed 20261013; their three repair repetitions vary the generator trajectory, not the training seed. Gold tests each finding's visibility through counterfactual paired renderings of the current candidate and supplies only diagnoses supported by the current scan. It reveals neither reference source nor correct parameter values.

We compare final-program success across coding models and feedback conditions. \Cref{fig:supp_openhands} reports 95\% percentile intervals from 1,000 source-object bootstrap draws (seed 20261116), retaining all three attempts of each sampled object; the intervals are shown as whiskers. With Qwen3.8-Flash, Ordinary succeeds in 37 of 132 attempts, Evidence in 23, no feedback in 2, and visible-evidence Gold in 71. With GPT-6.1-Terra, the corresponding counts are 93, 70, 99, and 125. Ordinary has higher repair success than Evidence with both coding models. For GPT-6.1-Terra, all six automatic feedback conditions have success point estimates below the no-feedback condition.


\ifdefined\fullincludegraphics
  \begin{figure}[t]
    \centering
    \let\includegraphics\fullincludegraphics
    \includegraphics[width=\textwidth]{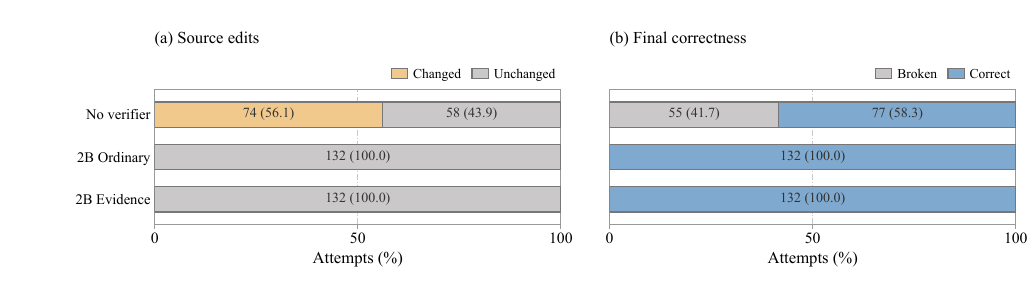}
    \caption{\textbf{Clean-program safety with Qwen3.8-Flash.} Each condition has 132 attempts on 44 clean counterparts. Segment labels give counts and percentages. Editing and final correctness are separate overlapping outcomes, rather than additive event categories. Both trained verifiers stop before an edit.}
    \label{fig:supp_clean_safety}
  \end{figure}
\else
  \begin{figure}[htbp]
    \centering
    \includegraphics[width=\linewidth]{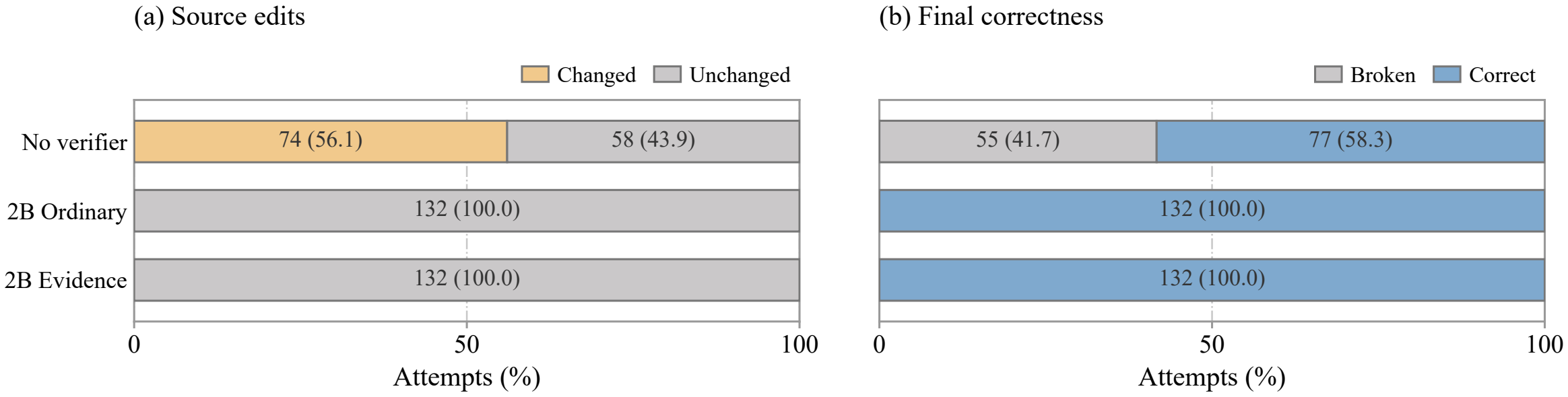}
    \caption{\textbf{Clean-program safety with Qwen3.8-Flash.} Each condition has 132 attempts on 44 clean counterparts. Segment labels give counts and percentages. Editing and final correctness are separate overlapping outcomes, rather than additive event categories. Both trained verifiers stop before an edit.}
    \label{fig:supp_clean_safety}
  \end{figure}
\fi

\subsection{Safety on Initially Correct Programs}
\label{sec:supp_clean_safety}

We then test whether feedback prevents unnecessary edits to initially correct programs. The same three-repeat protocol uses Qwen3.8-Flash on the 44 clean counterparts of the defective validation objects (19 Easy, 15 Medium, and 10 Hard), comparing no verifier, 2B Ordinary, and 2B Evidence for 396 attempts. Both trained verifiers reuse training seed 20261013. All 44 initial programs pass the independent checks, and their 286 initial renderings match the frozen inputs pixel for pixel. In \cref{fig:supp_clean_safety}, source changed counts attempts with at least one accepted program version differing from the initial source; broken counts final programs that fail the same independent checks after passing initially. Both trained verifiers return pass on the initial clean inputs and stop all 132 attempts per condition before a generator edit. Both SFT conditions have a broken-final-program difference of $-41.67$ percentage points relative to no verifier (95\% paired interval $[-50.76,-31.82]$). Differences use 1,000 paired bootstrap draws over source objects, retaining all three repetitions and sharing sampled objects across conditions.

\subsection{Recovery of Injected Physical Parameters}
\label{sec:supp_openhands_physical}

Beyond final-program success, we separately check recovery of the physical parameters corresponding to the 54 injected defects in the 44 cases: 9 visible at rest, 42 exposed only after motion, and 3 not exposed by the scan. Physically equivalent expressions are accepted. The motion and rest groups in \cref{fig:supp_openhands_physical} contain $42\times3=126$ and $9\times3=27$ defect-attempt pairs, respectively; unexposed defects are outside these two groups. Recovery bounds are percentages of all defect-attempt pairs in each group. In \cref{fig:supp_openhands_physical}, the lower bound counts confirmed recoveries, and the upper bound additionally counts all unassessable items as recovered. An initially equivalent joint-anchor displacement along its axis receives no repair credit, and its case remains included.

Because geometric success does not require exact parameter restoration, one successful Gold program retains about 20.5\,mm of an injected offset while satisfying the frozen geometry thresholds; its physical defect is correctly marked unrecovered. The state driver uses candidate joint limits. Inspection of all 121 successful programs in the original five-condition batch found no numerical change to those limits, but the checks establish correctness only at the prescribed states, not throughout continuous motion.

\ifdefined\fullincludegraphics
  \begin{figure}[t]
    \centering
    \let\includegraphics\fullincludegraphics
    \includegraphics[width=\textwidth]{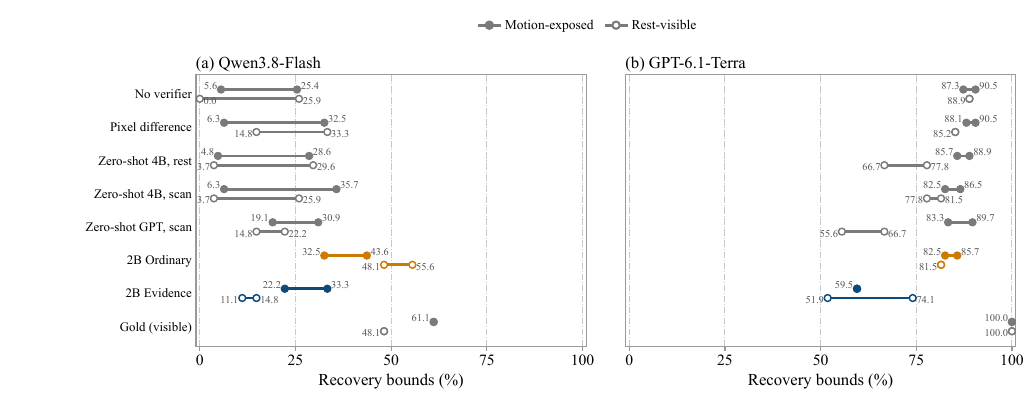}
    \caption{\textbf{Physical recovery bounds.} Endpoints span confirmed recovery to confirmed plus unassessable recovery; these are recovery bounds, not confidence intervals. Motion and rest denominators are 126 and 27 defect-attempt pairs per condition.}
    \label{fig:supp_openhands_physical}
  \end{figure}
\else
  \begin{figure}[htbp]
    \centering
    \includegraphics[width=\linewidth]{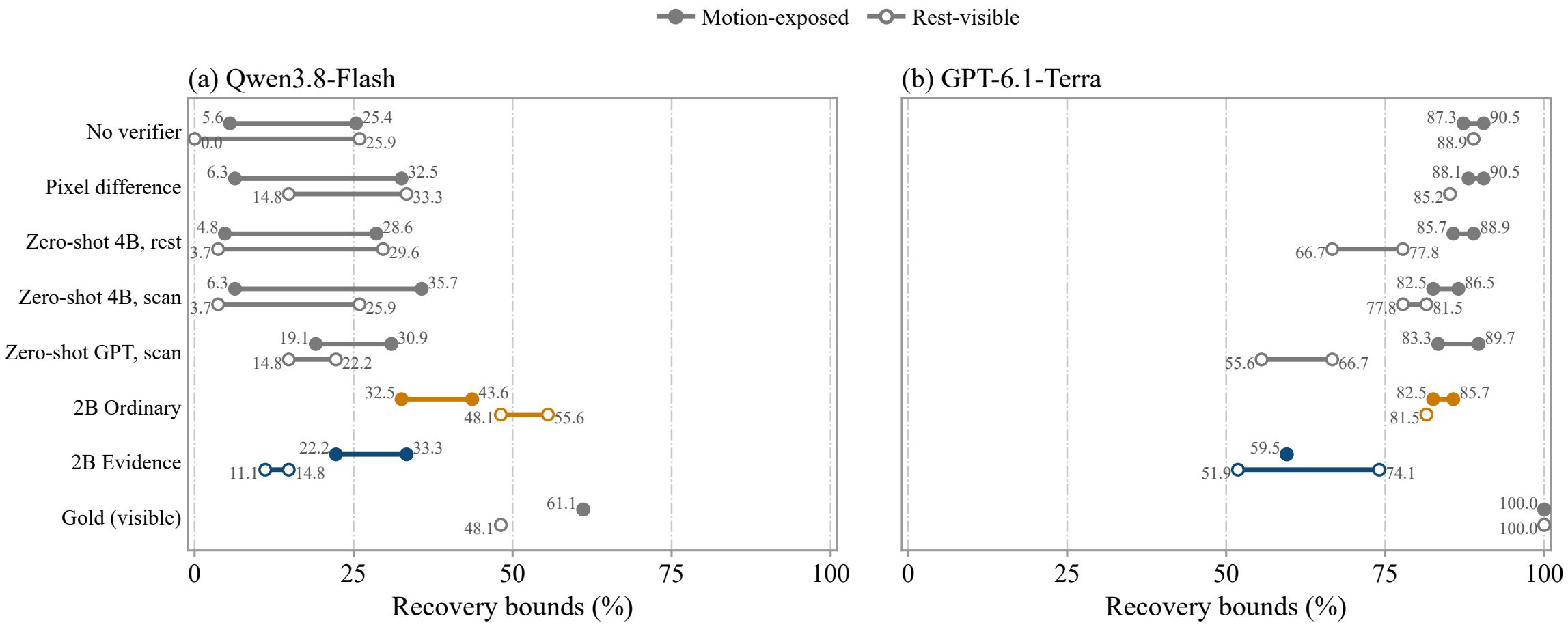}
    \caption{\textbf{Physical recovery bounds.} Endpoints span confirmed recovery to confirmed plus unassessable recovery; these are recovery bounds, not confidence intervals. Motion and rest denominators are 126 and 27 defect-attempt pairs per condition.}
    \label{fig:supp_openhands_physical}
  \end{figure}
\fi

\begin{table}[!htbp]
\centering
\ifdefined\fullincludegraphics
  \normalsize
  \renewcommand{\arraystretch}{1.2}
  \setlength{\tabcolsep}{7pt}
\else
  \footnotesize
  \setlength{\tabcolsep}{2.5pt}
\fi
\caption{\textbf{Unassessable physical recoveries.} M: motion, denominator 126; R: rest, denominator 27.}
\label{tab:supp_unassessable}
\begin{tabular}{@{}lcccc@{}}
\toprule
& \multicolumn{2}{c}{Qwen3.8-Flash} & \multicolumn{2}{c}{GPT-6.1-Terra} \\
Verifier & M & R & M & R \\
\midrule
None & 25 & 7 & 4 & 0 \\
Pixel difference & 33 & 5 & 3 & 0 \\
Zero-shot 4B, rest & 30 & 7 & 4 & 3 \\
Zero-shot 4B, scan & 37 & 6 & 5 & 1 \\
Zero-shot GPT, scan & 15 & 2 & 8 & 3 \\
2B Ordinary & 14 & 2 & 4 & 0 \\
2B Evidence & 14 & 1 & 0 & 6 \\
Gold (visible) & 0 & 0 & 0 & 0 \\
\bottomrule
\end{tabular}
\end{table}



\begin{table*}[t]
  \centering
  \ifdefined\fullincludegraphics
    \normalsize
    \renewcommand{\arraystretch}{1.2}
    \setlength{\tabcolsep}{4pt}
  \else
    \setlength{\tabcolsep}{4pt}
    \footnotesize
  \fi

  \caption{\textbf{Mean cost to first success and total token consumption in the OpenHands experiment.} Submissions and tokens to first success are averaged over the $n$ attempts whose final programs pass; total tokens include all 132 attempts per condition. Token counts include input and output for both the coding model and the model verifier.}
  \label{tab:supp_openhands_cost}

  \begin{tabular}{@{}llrccc@{}}
    \toprule
    Coding model & Verifier & $n$ &
    \shortstack{Submissions to\\first success} &
    \shortstack{Tokens to\\first success (k)} &
    Total tokens (M) \\
    \midrule
    Qwen3.8-Flash & None & 2 & 1.00 & 323.49 & 81.378 \\
     & Pixel difference & 5 & 2.00 & 263.46 & 76.117 \\
     & Zero-shot 4B, at rest & 2 & 2.00 & 558.78 & 75.220 \\
     & Zero-shot 4B, fixed scan & 2 & 2.50 & 739.55 & 75.756 \\
     & Zero-shot GPT, fixed scan & 13 & 1.46 & 233.32 & 71.387 \\
     & 2B Ordinary & 37 & 1.27 & 233.49 & 57.089 \\
     & 2B Evidence & 23 & 1.22 & 205.88 & 61.493 \\
     & Gold (visible only) & 71 & 1.37 & 292.94 & 54.414 \\
    \midrule
    GPT-6.1-Terra & None & 99 & 1.22 & 53.45 & 12.467 \\
     & Pixel difference & 98 & 1.21 & 52.99 & 8.506 \\
     & Zero-shot 4B, at rest & 95 & 1.29 & 59.22 & 11.236 \\
     & Zero-shot 4B, fixed scan & 97 & 1.25 & 58.88 & 11.348 \\
     & Zero-shot GPT, fixed scan & 96 & 1.32 & 61.49 & 11.374 \\
     & 2B Ordinary & 93 & 1.47 & 65.37 & 10.274 \\
     & 2B Evidence & 70 & 1.44 & 59.28 & 11.400 \\
     & Gold (visible only) & 125 & 1.14 & 51.29 & 7.047 \\
    \bottomrule
  \end{tabular}
\end{table*}

We quantify the cost of successful repair. \Cref{tab:supp_openhands_cost} reports mean repair submissions and mean token consumption up to first success over the $n$ attempts whose final programs pass. Tokens include input and output for both the generator and the model verifier. Total tokens sum consumption over all 132 attempts per condition, including failures.


\section{Diagnostic Reliability}
\label{sec:supp_diagnosis}

\begin{figure*}[!t]
  \centering
  \includegraphics[width=\textwidth]{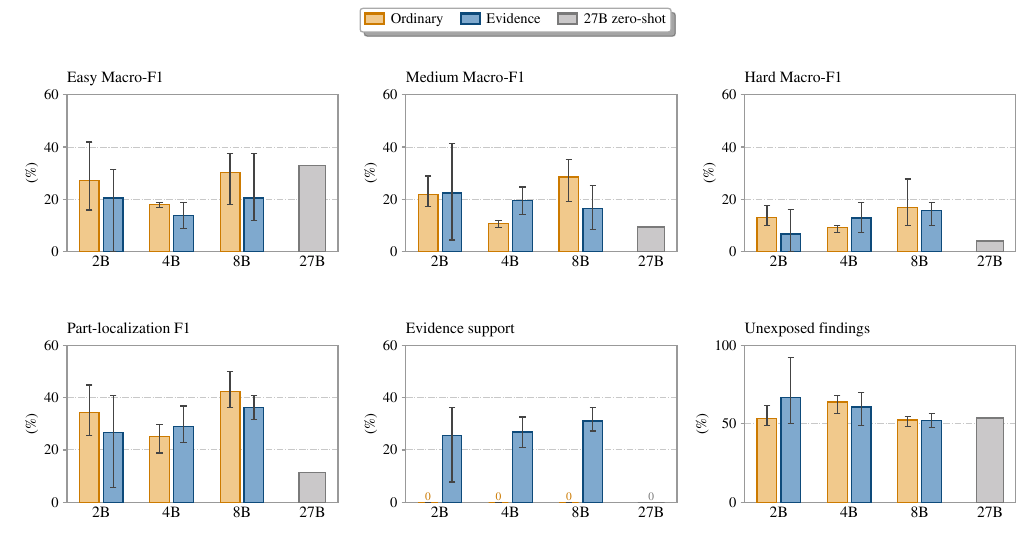}
  \caption{\textbf{Diagnostic metrics on 104 admitted validation cases.} Bars show Ordinary and Evidence three-seed means; whiskers span seeds. Gray 27B bars are single-run zero-shot results. Zero-shot 2B/4B/8B models report no findings and have zero F1; their finding-based support rates are undefined and omitted. Findings and none-exposed rates remain in \cref{tab:supp_recognition_production}.}
  \label{fig:supp_recognition}
\end{figure*}

This section examines diagnostic reliability across model sizes on validation and test, then checks whether the main supervision patterns reproduce under an independent training and hardware environment.

\subsection{Diagnostic Performance Across Model Scales}
\label{sec:supp_recognition}

\begin{figure}[!htbp]
  \centering
  \includegraphics[width=\linewidth]{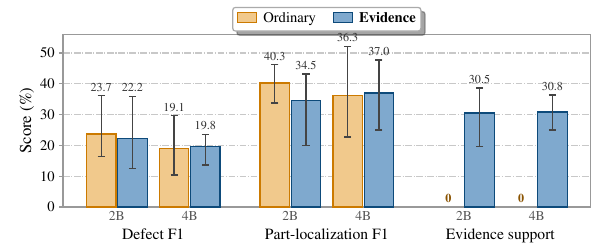}
  \caption{\textbf{Independent diagnostic reproduction.} Bars show three-seed means and whiskers span their minimum and maximum on 104 admitted validation cases. Zero-shot F1 is zero and evidence support undefined; these baselines are omitted. Ordinary support is zero because all observations are cited.}
  \label{fig:supp_recognition_reproduction}
\end{figure}

\begin{figure*}[!t]
  \centering
  \includegraphics[width=\textwidth]{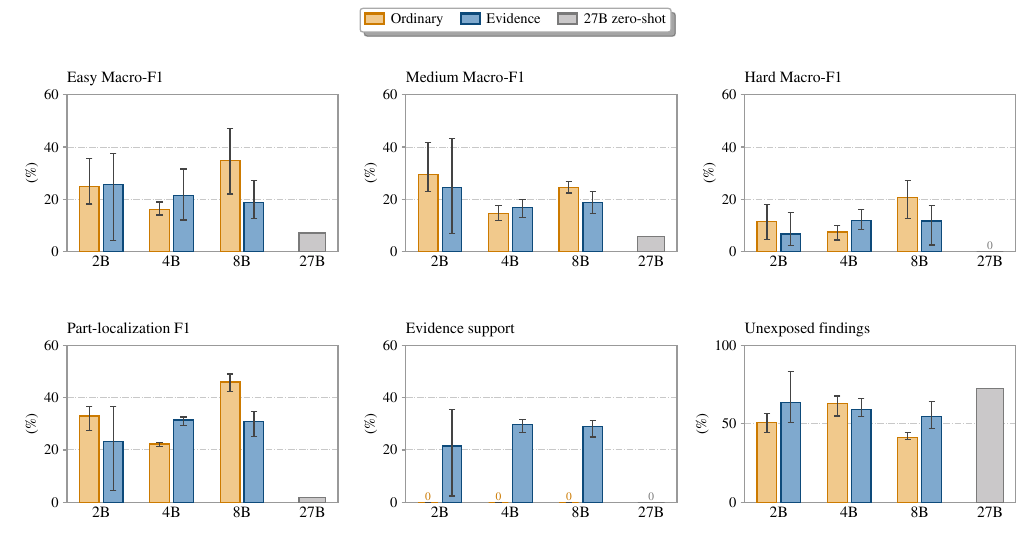}
  \caption{\textbf{Diagnostic metrics on 180 test cases.} Bars show Ordinary and Evidence three-seed means; whiskers span seeds. Gray 27B bars are single-run zero-shot results. Zero-shot 2B/4B/8B models report no findings and have zero F1; their finding-based support rates are undefined and omitted.}
  \label{fig:supp_recognition_test}
\end{figure*}

Defect recognition, part localization, and evidence support are compared across the 2B, 4B, and 8B models at each difficulty level.
\Cref{fig:supp_recognition,fig:supp_recognition_test} report these metrics on the \paper{} validation and test splits using evaluations on NVIDIA L40S GPUs. The two figures use the same models, metrics, and aggregation: SFT bars are means over three training seeds and whiskers span their minimum and maximum; zero-shot models use one run, and Qwen3.8-27B uses thinking. The Findings column in \cref{tab:supp_recognition_production} gives the number of predicted findings per evaluation run; the remaining metrics are percentages. Loc.\ is part-localization micro-F1. Per-tier Macro-F1 averages all five defect categories, assigning zero to categories absent from the tier. Support follows \cref{sec:setup}; Unexp.\ measures findings not visible in the input, and None exp.\ measures findings on cases without a visible defect. These finding-based rates exclude runs without findings; zero-shot 2B/4B/8B rows are omitted.

Across these scales, no Qwen3-VL model reports a defect without fine-tuning.

As an additional zero-shot baseline, Kimi K3 completes one diagnosis run per split. On the 104 admitted validation cases, defect Macro-F1 is 20.2\%, part-localization F1 is 8.5\%, and evidence support is 1.4\%; on the 180 test cases, the corresponding values are 13.2\%, 12.0\%, and 3.2\%.

\subsection{Independent Training Reproduction}
\label{sec:supp_recognition_reproduction}

We then test reproducibility with an independent run using Qwen3-VL-2B-Instruct and Qwen3-VL-4B-Instruct on an NVIDIA RTX PRO 5000 72GB Blackwell GPU, reported in \cref{fig:supp_recognition_reproduction}.
Each size and supervision condition was trained independently from the pretrained model, using the same 600 \paper{} training cases, LoRA rank 8 and alpha 16, learning rate $2\times10^{-4}$, and three epochs (1,800 updates).
The three training seeds are 20261013, 20261113, and 20261213.
Evaluation uses greedy decoding with at most 512 new tokens and the complete frozen reference--candidate image sequence for each case: four images for Easy, six for Medium, and twelve for Hard.
Both supervision conditions are scored against the same evidence-constrained targets on the 104 admitted validation cases from 60 source objects; this reproduction does not evaluate the test split.

For interpretation, all values in \cref{fig:supp_recognition_reproduction} are percentages. Bars give means over the three training seeds and whiskers show their minimum and maximum. Zero-shot models use one run and are omitted from the plot. Defect Macro-F1 is computed from the full admitted split over all five categories. Part-localization micro-F1 and evidence support follow \cref{sec:setup}. The zero-shot models report no findings, so their evidence support is undefined.
Evidence supervision yields about 31\% evidence support at both sizes; Ordinary supervision cites all observations and receives zero under this criterion.
The defect F1 seed ranges overlap between supervision conditions at both sizes, and the higher mean alternates with model size.

\section{Evidence-Grounded Diagnosis}
\label{sec:supp_evidence}

This section separates two questions: how evidence supervision changes recognition and citation behavior under the full scan, and how trained models behave after observations exposing the annotated defect are withheld.

\subsection{Evidence Supervision Effects}
\label{sec:supp_evidence_supervision}

\begin{figure}[t]
  \centering
  \includegraphics[width=\linewidth]{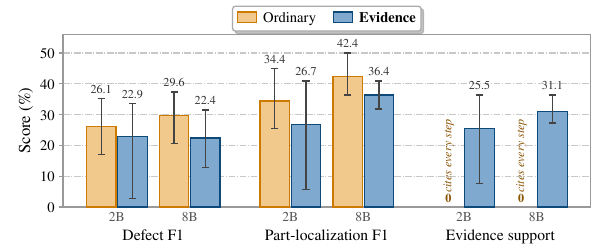}
  \caption{\textbf{Effect of supervision on diagnosis and cited visual evidence.}
  Bars are means over training seeds at 2B and 8B, and error bars span the seeds. Only Evidence SFT produces supported findings, without raising defect F1.}
  \label{fig:supervision}
\end{figure}

Supervision under the complete validation input is compared. The exposing observations are cited for 25 to 31 percent of the findings by Evidence models at every model size. Ordinary models cite all observations, yielding zero evidence support because not every cited observation reveals the defect.
Which supervision gives the higher defect F1 depends on the size and the split: on validation, Ordinary is ahead at 2B and 8B and Evidence at 4B, and the seed ranges overlap throughout.
\Cref{fig:supervision} shows these validation means and seed ranges at 2B and 8B.
For both supervisions, 52 to 67 percent of the findings on validation name a defect that is not visible in the input (Unexp.); one 2B Evidence seed also reports findings on cases without any exposing observation (None exp.).

\subsection{Diagnosis Under Evidence Withholding}
\label{sec:supp_withheld_evaluation}
\begin{figure*}[h]
  \centering
  \includegraphics[width=\textwidth]{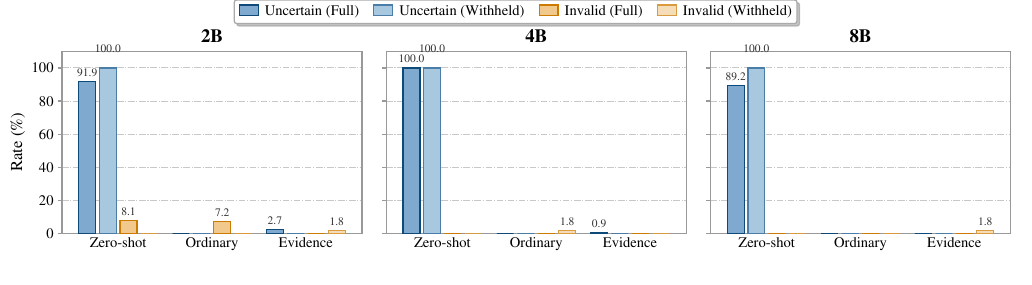}
  \caption{\textbf{Uncertain verdicts and invalid outputs after withholding exposing observations.} Rates are percentages of the same 37 defective cases as \cref{fig:supp_withheld_findings}. SFT entries (Ordinary and Evidence) are means over three training seeds; zero-shot models use one run. Columns show model sizes (2B/4B/8B); bars show four metrics under Full vs.\ Withheld observation conditions.}
  \label{fig:supp_withheld}
\end{figure*}

Whether predictions persist after their annotated visual support is removed is tested.
\Cref{fig:supp_withheld_findings,fig:supp_withheld} give the full-input and withheld-input results on the same 37 defective validation cases: 16 Easy, 13 Medium, and 8 Hard. For each case, we remove every view--joint-state observation cell cited by an Evidence target, retain the first task-reference image, and keep the case only when at least one exposing cell is removed and at least one other cell remains. The public history and image order are rebuilt with consecutive citation indices; the derived target is \textsc{uncertain} with no findings. The existing 2B, 4B, and 8B checkpoints are evaluated without retraining, giving 21 withheld-input runs.

After withholding, the share of cases naming an annotated defect falls from 30.6--53.2\% with the full scan to 2.7--17.1\%. Every trained model has a zero \textsc{uncertain} rate on the withheld input. The reported finding and status rates use the parsed verdict when valid and a lenient JSON parse otherwise; invalid-output rates are shown alongside them. A case counts as reporting an annotated defect when its response names at least one of that case's annotated defect IDs.

\section{Observation and Selection Policies}
\label{sec:supp_selection}
\label{sec:supp_observations}

This section first isolates how viewpoint changes and joint motion affect visibility and diagnosis, then compares fixed, random, and privileged oracle selection under matched acquisition budgets, and finally reports an earlier learned-policy pilot under its separate protocol.

\subsection{Observation-Driven Diagnosis}
\label{sec:supp_observation_protocols}

The effects of viewpoint changes and joint motion on visibility and diagnosis are isolated by evaluating subsets of the frozen \paper{} images.
Viewpoint changes use both rest views, joint motion uses the first viewpoint with all available joint states, and the full sequence combines both. Motion and full scans cover the 104 admitted validation cases, while viewpoint changes cover the 30 Hard cases.
All conditions use Qwen3-VL at 2B, 4B, and 8B with the same Ordinary and Evidence SFT checkpoints, without retraining for the subsets. Macro-F1 is reported as means over three training seeds.
Visibility is the percentage of defective cases with at least one exposing observation under the frozen pixel-exposure annotations, which attribute exposure to the first annotated defect in cases with two defects. Its denominators are 44 for motion and full scans and 10 for viewpoint changes.
Targets for shortened inputs retain only findings with at least one exposing observation in that subset, with evidence indices remapped accordingly. N/E denotes conditions without the required observations; Base models achieve zero defect F1 under all three conditions.

\begin{figure*}[h]
  \centering
  \includegraphics[width=\linewidth]{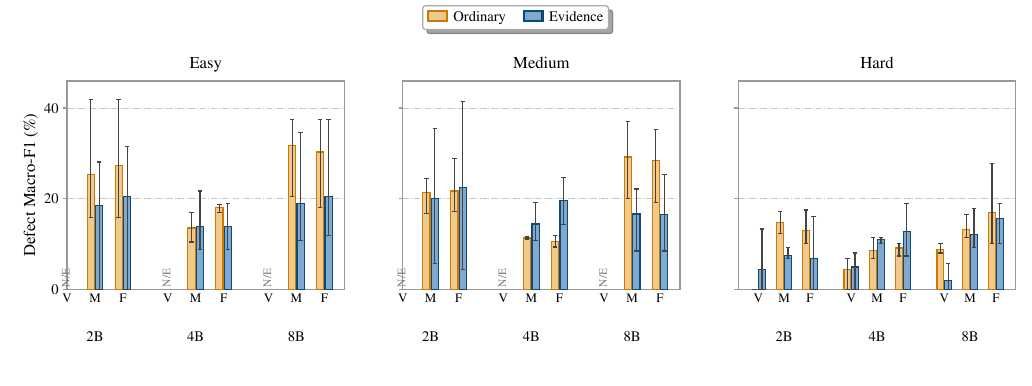}
  \captionof{figure}{\textbf{Diagnosis from observation subsets.} V: viewpoints; M: motion; F: full. Bars show five-category Macro-F1 means and whiskers the three-seed minimum--maximum range. N/E denotes unavailable inputs. \Cref{tab:supp_acquisition} retains overall F1 and visibility counts.}
  \label{fig:supp_observation_subsets}
\end{figure*}

The resulting per-tier comparisons appear in \cref{fig:supp_observation_subsets} for the observation conditions in \cref{fig:headroom}(a), using the same retained Evidence targets and seed aggregation. \Cref{tab:supp_acquisition} gives visibility counts and overall Macro-F1. Viewpoint changes cover the 30 Hard cases; motion and full scans cover all 104 admitted cases, as detailed in \cref{sec:results_acquisition}.

\ifdefined\fullincludegraphics
  \begin{figure}[t]
    \centering
    \let\includegraphics\fullincludegraphics
    \includegraphics[width=\textwidth]{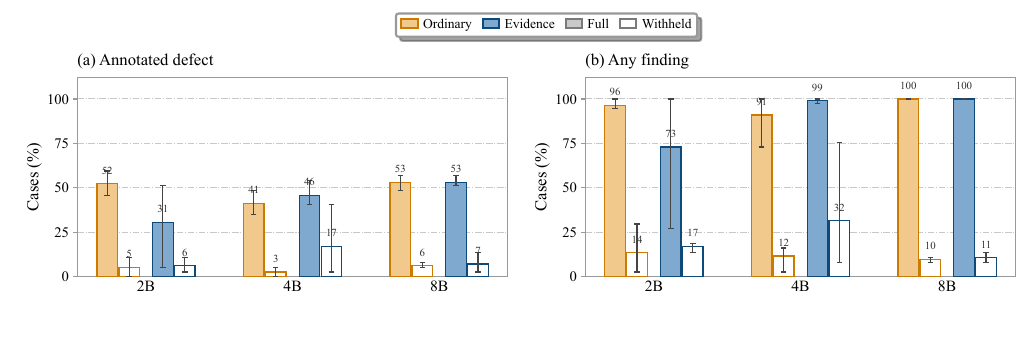}
    \caption{\textbf{Findings after withholding exposing observations.} Colored fills show full inputs; open bars show withheld inputs. Orange and blue denote Ordinary and Evidence. Whiskers span three training seeds on the same 37 cases. Zero-shot models produce no findings and are omitted; \cref{fig:supp_withheld} retains all uncertain and invalid-output rates.}
    \label{fig:supp_withheld_findings}
  \end{figure}
\else
  \begin{figure}[t]
    \centering
    \includegraphics[width=\linewidth]{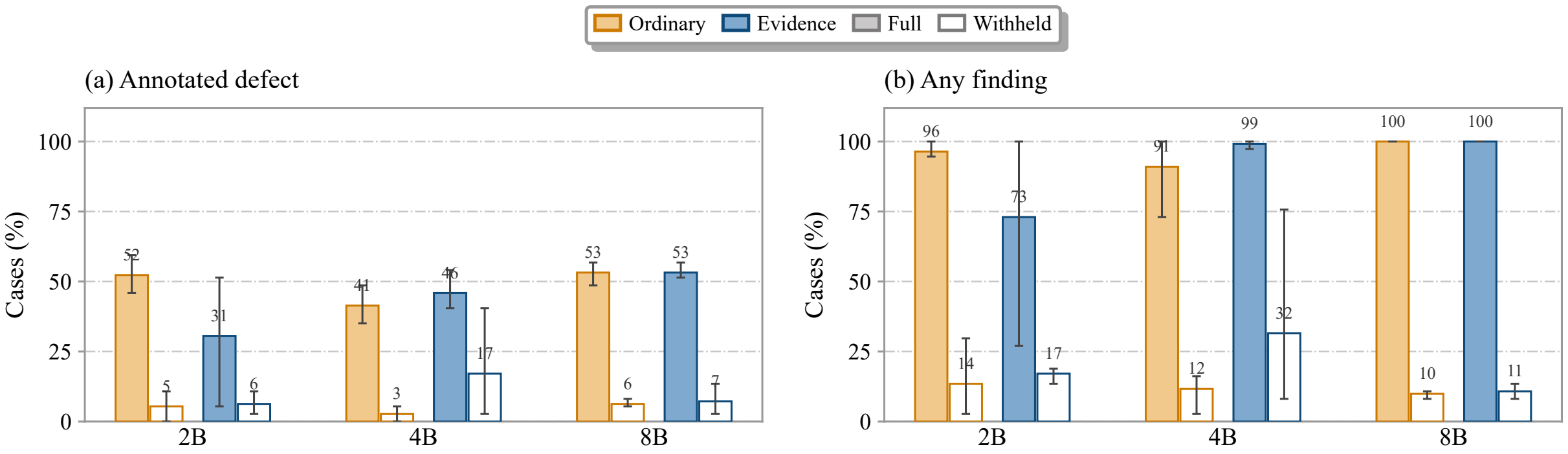}
    \caption{\textbf{Findings after withholding exposing observations.} Colored fills show full inputs; open bars show withheld inputs. Orange and blue denote Ordinary and Evidence. Whiskers span three training seeds on the same 37 cases. Zero-shot models produce no findings and are omitted; \cref{fig:supp_withheld} retains all uncertain and invalid-output rates.}
    \label{fig:supp_withheld_findings}
  \end{figure}
\fi

\subsection{Observation Selection Baselines}
\label{sec:supp_budget_selection}
Budgeted selection is first evaluated on an extended observation grid using 34 admitted single-defect validation cases, comprising 19 Easy cases and 15 Medium cases.
These include 5 part offsets, 12 joint-axis errors, and 17 direction flips. The ten composite cases are excluded because their exposure records do not attribute visibility to each defect separately.
The grid contains 12 static viewpoints and each joint's distinct nonzero lower, midpoint, and upper positions from the front and front-oblique viewpoints, moving at most one joint at a time.
Fixed uses the configured target order; Random averages 100 shuffled orders. The greedy oracle uses privileged exposure annotations to maximize newly exposed defects per acquisition-path cost, including intermediate observations and restorations.
Every trajectory starts with a front-view observation costing one action; view changes, joint movements, and restorations each cost one additional action.

To compare the policies consistently, exposure measurement follows the pixel criterion in \cref{sec:data}.
For these single-defect cases, the reference is also the candidate with its defect removed, and defect-exposure recall equals case coverage. Paired images use $256\times256$ resolution and common reference-derived framing.
For Random, we first average the 100 orders within each case and then average across cases. \Cref{fig:headroom}(b) shows point estimates without bootstrap intervals; lines serve only as visual guides between measured budgets. All policies coincide at $K=1$ by construction.
All distinct selected sequences are replayed in the browser and checked against the grid; a second-platform reproduction using Chromium 143 on Linux yielded identical results.

\begin{table}[!htbp]
\centering
\ifdefined\fullincludegraphics
  \normalsize
  \renewcommand{\arraystretch}{1.25}
  \setlength{\tabcolsep}{9pt}
  \def\visibilitycountsize{\scriptsize}
\else
  \footnotesize
  \setlength{\tabcolsep}{2pt}
  \def\visibilitycountsize{\tiny}
\fi
\caption{\textbf{Observation-subset visibility counts.} Visibility percentages (exposed / defective). Views cover 30 Hard cases; motion/full cover 104 cases. N/E denotes Not Evaluated.}
\label{tab:supp_acquisition}\label{tab:supp_visibility}
\ifdefined\fullincludegraphics
  \begin{tabular}{@{}lcccc@{}}
\else
  \begin{tabular}{@{}lcccc@{}}
\fi
    \toprule
    Input & Easy & Medium & Hard & All \\
    \midrule
    Views & N/E & N/E & 40.0 {\visibilitycountsize(4/10)} & 40.0 {\visibilitycountsize(4/10)} \\
    Motion & 100.0 {\visibilitycountsize(19/19)} & 100.0 {\visibilitycountsize(15/15)} & 90.0 {\visibilitycountsize(9/10)} & 97.7 {\visibilitycountsize(43/44)} \\
    Full & 100.0 {\visibilitycountsize(19/19)} & 100.0 {\visibilitycountsize(15/15)} & 100.0 {\visibilitycountsize(10/10)} & 100.0 {\visibilitycountsize(44/44)} \\
    \bottomrule
\ifdefined\fullincludegraphics
  \end{tabular}
\else
  \end{tabular}
\fi
\end{table}

\begin{figure*}[t]
  \centering
  \includegraphics[width=\linewidth]{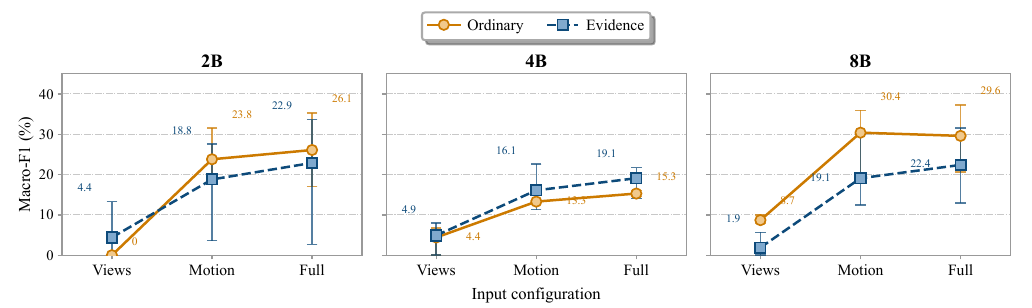}
  \caption{\textbf{Diagnostic performance across model scales.} Macro-F1 (\%) under three input configurations (Views, Motion, Full) for 2B, 4B, and 8B models, comparing Ordinary and Evidence supervision. Points show means over three training seeds; error bars span the observed minimum--maximum range. Views cover 30 Hard cases; motion/full cover 104 cases. Base F1 is zero.}
  \label{fig:supp_diagnostic_performance}
\end{figure*}

\subsection{Learned Observation-Policy Pilot}
\label{sec:supp_pilot}

We next contextualize the oracle analysis with an earlier learned-policy pilot.
In this pilot, we trained a Qwen3-VL-2B action policy on trajectories of an oracle that selects with the exposure records, and we report it here for completeness.
The pilot uses an earlier protocol with its own validation set of 28 cases from seven held-out objects and budgets of two, four and six observations, and its action policy uses LoRA with rank 4 and scaling factor 8.
At budgets of two and four the learned policy exposes more defects than the fixed order, although the advantage is concentrated in one object, and at a budget of six the fixed order exposes more.

\subsubsection{Policy Training Objective}
\label{sec:supp_training}

Within this pilot, we train the observation policy using SFT on oracle-derived action trajectories. At each step, the model receives a reference image, the acquired observation history, the available actions, and the remaining observation budget. It predicts the next observation action in a structured format.

For action supervision, we use an assistant-only cross-entropy objective. When multiple target actions share the same observable history, their empirical frequencies are retained rather than assigning a single deterministic target. The training objective is

\begin{equation}
\begin{aligned}
\mathcal{L}_{\mathrm{action}}
&= -\frac{1}{|\mathcal{G}|}
\sum_{g \in \mathcal{G}}\sum_{a \in \mathcal{A}_g}
\frac{q_g(a)}{|y_{g,a}|} \\
&\qquad {}\times\sum_{t=1}^{|y_{g,a}|}
\log p_\theta(y_{g,a,t}\mid x_g,y_{g,a,<t}).
\end{aligned}
\end{equation}

where $\mathcal{G}$ denotes groups of identical observable histories, $q_g(a)$ is the empirical teacher probability of action $a$, and $y_{g,a}$ is its serialized action
response. Loss is computed only on assistant tokens; input text and image tokens are masked out.

\subsubsection{Representative Policy Outputs}
\label{sec:supp_examples}

We next inspect representative responses from Qwen3-VL-2B-Instruct on held-out validation prefixes. The examples illustrate the structured action interface and the distinction between valid observation actions and unsupported termination decisions. Whitespace is adjusted for presentation.

\noindent\textbf{View selection.}
For view selection, the action-SFT model requests an additional oblique view:

\begingroup
\scriptsize
\begin{verbatim}
{"action": {
  "type": "request_view",
  "view_id": "oblique_fr"
}}
\end{verbatim}
\endgroup

\noindent\textbf{Joint actuation.}
For joint actuation, the model selects a joint and moves it to its limit state, allowing motion-dependent discrepancies to become observable:

\begingroup
\scriptsize
\begin{verbatim}
{"action": {
  "detent": "limit",
  "joint_id": "joint_0",
  "type": "actuate_joint"
}}
\end{verbatim}
\endgroup

\noindent\textbf{Insufficient evidence.}
As a failure case, an unfine-tuned model produces the following response:

\begingroup
\scriptsize
\begin{verbatim}
{"verdict": {
  "status": "uncertain",
  "confidence": 0.5,
  "findings": [],
  "summary":
    "Not enough evidence to verify motion.",
  "limitations":
    ["No joint motion observed."]
}}
\end{verbatim}
\endgroup

This third response expresses insufficient evidence, but was generated under an action-only protocol and therefore failed output validation. It is included as a failure case rather than a valid action-SFT prediction. Under the diagnosis protocol, \texttt{uncertain} is a permissible verdict when the acquired observations do not support a definitive judgment.

\subsubsection{Training and Inference Cost}
\label{sec:supp_cost}

\begin{table}[!htbp]
\centering
\caption{\textbf{Computational cost of the action policy.} P50 and P95 summarize the latency of individual model generations over 121 validation prefixes per policy. Train gives training time, and VRAM gives peak PyTorch memory allocated during training.}
\label{tab:supp_compute}
\ifdefined\fullincludegraphics
  \normalsize
  \renewcommand{\arraystretch}{1.25}
  \setlength{\tabcolsep}{9pt}
  \begin{tabular}{@{}lcccc@{}}
\else
  \setlength{\tabcolsep}{3pt}
  \scriptsize
  \begin{tabular}{lcccc}
\fi
\hline
Method & P50 (ms) & P95 (ms) & Train (s) & VRAM (GiB) \\
\hline
Zero-shot & 386.2 & 405.2 & -- & -- \\
Action SFT & 364.6 & 390.6 & 347.9 & 10.724 \\
\hline
\ifdefined\fullincludegraphics
  \end{tabular}
\else
  \end{tabular}
\fi
\end{table}

Training cost and per-generation inference latency are quantified for the Qwen3-VL-2B action policy. The LoRA model is trained for three epochs using 496 groups of observable histories, resulting in 1,488 optimization steps. Training uses rank-4 LoRA with scaling factor 8 and a learning rate of $2\times10^{-4}$.

As detailed in \cref{tab:supp_compute}, inference latency is measured over 121 validation prefixes per model. VRAM denotes peak PyTorch allocated memory during training. The latency values represent individual model generations.

\subsubsection{Exposure and Diagnosis Under Matched Budgets}
\label{sec:supp_balance}

Finally, we evaluate four observation policies under matched budgets $K\in\{2,4,6\}$: zero-shot active selection, action SFT, fixed-order observation, and random observation. The validation set contains 28 cases from seven held-out objects, including 19 defective cases with 29 injected defects and nine clean cases. In \cref{fig:supp_pilot_budget}, exposure is the percentage of injected defects whose discrepancies are revealed by the acquired observations using a post-hoc pixel-difference proxy. Exact diagnosis requires the correct final defect-label set and verdict.

\ifdefined\fullincludegraphics
  \begin{figure}[!t]
    \centering
    \let\includegraphics\fullincludegraphics
    \includegraphics[width=\textwidth]{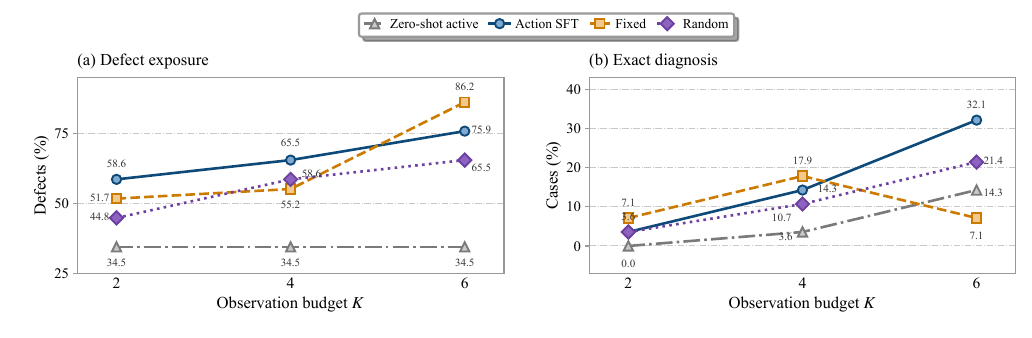}
    \caption{\textbf{Earlier observation-policy pilot.} Exposure uses 29 injected defects; exact diagnosis uses 28 cases from seven held-out objects. Lines connect measured budgets. All exact diagnoses are clean cases; none of the 19 defective cases is diagnosed exactly.}
    \label{fig:supp_pilot_budget}
  \end{figure}
\else
  \begin{figure}[!t]
    \centering
    \includegraphics[width=\linewidth]{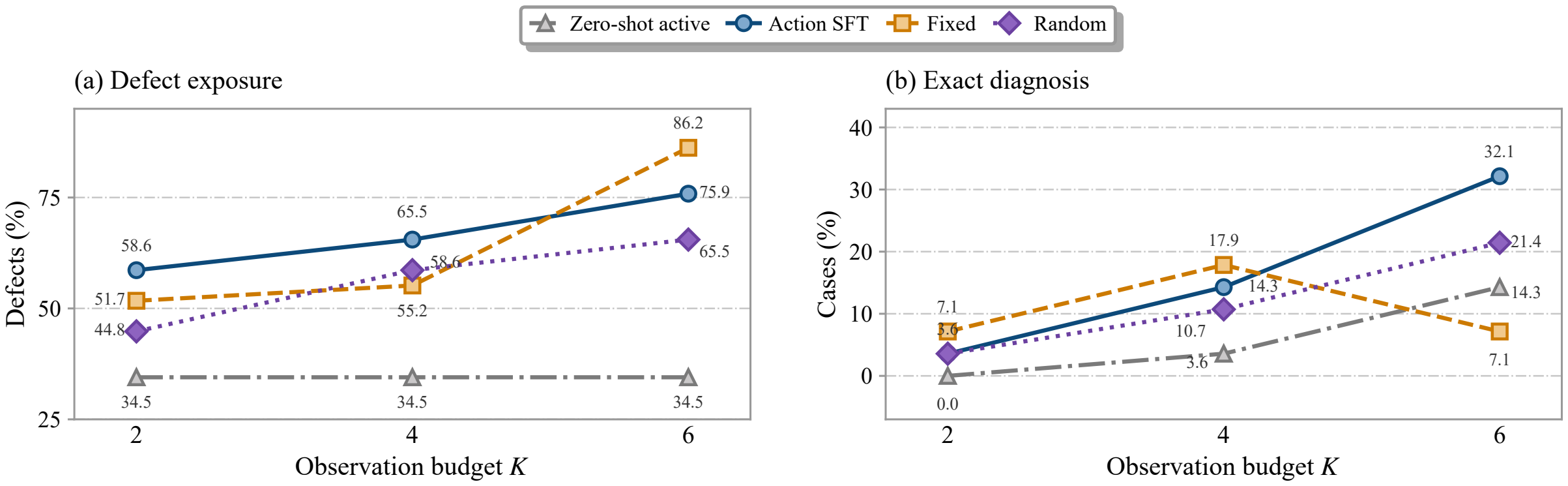}
    \caption{\textbf{Earlier observation-policy pilot.} Exposure uses 29 injected defects; exact diagnosis uses 28 cases from seven held-out objects. Lines connect measured budgets. All exact diagnoses are clean cases; none of the 19 defective cases is diagnosed exactly.}
    \label{fig:supp_pilot_budget}
  \end{figure}
\fi

At smaller observation budgets, action SFT exposes more defects than fixed-order observation, improving exposure by 6.9 and 10.3 percentage points for $K=2$ and $K=4$, respectively. At $K=6$, the fixed policy achieves higher exposure (25/29 versus 22/29).

Importantly, exposure does not necessarily translate into successful diagnosis. None of the 19 defective cases is correctly diagnosed by the frozen diagnosis model under the evaluated policies; the exact predictions in \cref{fig:supp_pilot_budget} correspond to clean cases. These results indicate that improved evidence acquisition alone is insufficient without reliable evidence interpretation.

\section{Limitations and Future Work}
\label{sec:supp_limitations}
\label{sec:supp_future_work}

The verifier in \paper{} operates under a fixed observation protocol: given predetermined camera viewpoints and joint states, it diagnoses defects from the resulting images but does not decide what to observe next. Joint motion from a single viewpoint exposes a defect in 43 of 44 defective validation cases. Evidence acquisition and diagnosis are nonetheless decoupled, which leaves open the question of how to gather evidence when the fixed views do not reveal a defect—a situation more likely to arise as the benchmark expands to the remaining 24 taxonomy types.

The benchmark itself covers five of the 29 defect types in our taxonomy. These five span both structural and kinematic categories and admit reliable injection and geometric verification. The remaining types include runtime behaviors that require physical probing or observation over continuous motion; they are defined in the taxonomy but not yet evaluated. Candidate programs are derived from verified references through controlled injection, so the error distribution reflects the injection process rather than the mistakes that coding models make in open-ended generation.

Building on these observations, a natural next step is to train observation policies that choose camera viewpoints and joint states according to the verifier's unresolved findings. Unlike prior work that moves the camera to inspect occluded regions, such policies would couple evidence acquisition with diagnosis: the verifier would select observations specifically to confirm or rule out hypothesized defects, and the policies would be evaluated by downstream repair success rather than classification accuracy alone. Measuring full episode latency—including model inference, rendering, and joint actuation—would make the cost of additional observations explicit.

Completing the benchmark to cover all 29 taxonomy types would test whether verifier feedback generalizes beyond the current categories. This includes runtime defects that require probing or temporal observation, as well as naturally occurring errors from coding models. Human annotations of each finding's visibility, together with geometric checks over continuous motion, would support richer supervision and evaluation.
\stopsupplementarycontents

\end{document}